\documentclass{article}
\usepackage[preprint]{icml2027}
\usepackage{microtype}
\usepackage{graphicx}
\usepackage{placeins}
\usepackage{xcolor}
\usepackage{hyperref}
\usepackage{amsmath}
\usepackage{amssymb}
\usepackage{mathtools}
\usepackage{amsthm}
\usepackage{tikz}
\usepackage{enumitem}
\usepackage[capitalize,noabbrev]{cleveref}
\usetikzlibrary{arrows.meta}

\theoremstyle{plain}
\newtheorem{theorem}{Theorem}
\newtheorem{proposition}[theorem]{Proposition}
\theoremstyle{definition}
\newtheorem{definition}[theorem]{Definition}

\theoremstyle{remark}

\DeclareMathOperator*{\argmin}{arg\,min}

\icmltitlerunning{Risk-Averse Counterfactual Decision-Making}

\begin{document}

\twocolumn[
  \icmltitle{Risk-Averse Counterfactual Decision-Making under Bandit Feedback}
  \begin{icmlauthorlist}
    \icmlauthor{Matteo Zecchin}{eurecom}
    \icmlauthor{Osvaldo Simeone}{nulondon}
  \end{icmlauthorlist}
  \icmlaffiliation{eurecom}{Communication Systems Department, EURECOM, 06410 Sophia Antipolis, France}
  \icmlaffiliation{nulondon}{Institute for Intelligent Networked Systems (INSI), Northeastern University London, E1W 1LP London, UK}
  \icmlcorrespondingauthor{Matteo Zecchin}{zecchin@eurecom.fr}
  \vskip 0.3in
]

\printAffiliationsAndNotice{The work of O. Simeone was supported by an Open Fellowship of the EPSRC (EP/W024101/1), by the EPSRC (EP/X011852/1), and by the European Union (ERC, CONTRACT, 101198347).\par\noindent}
\begin{abstract}
Prediction sets have recently been shown to be optimal for risk-averse decision-making based on factual losses. In this work, we extend this optimality result to counterfactual losses, i.e., to losses dependent on multiple potential outcomes, assuming access only to the factual outcome (bandit feedback). To account for the unidentifiability of the joint distribution of potential outcomes, we adopt a distributionally robust formulation of the decision problem. We establish that the problem can be equivalently solved by optimizing over prediction sets in the space of potential outcomes that are obtained by merging marginal e-values or p-values. For a class of pairwise counterfactual losses, including several notions of regret, we explicitly characterize the oracle solution. Building on these results, we develop an optimize-then-calibrate procedure with finite-sample risk guarantees and evaluate it on synthetic data and a real-world large language model routing task.
\end{abstract}

\section{Introduction}

Modern decision-making is often guided by predictions from machine learning (ML) models. For example, autonomous vehicles plan their trajectories using forecasts of the future positions of surrounding vehicles \citep{lindemann2023safe}; robotic arms use learned world models to plan how to grasp unfamiliar objects \citep{assran2025vjepa2}; and large language model (LLM) routers use predictions of response quality to select a model for a given prompt \citep{tsiourvas2026causal}.

The use of ML predictions in downstream decision-making has motivated the development of conformal methods \mbox{\citep{vovk2005algorithmic}} that leverage prediction sets to provide statistical guarantees on the performance of the resulting decisions \citep{lekeufack2024conformal,angelopoulos2024conformal,zecchin2024forking,prinster2026conformal}. In the context of risk-averse decision-making, i.e., policy design with probabilistic loss certification, \citet{kiyani} have established the optimality of prediction sets as an interface between prediction and risk-averse decision-making. This result was recently extended by \citet{zheng2026prediction} to settings in which each action is associated with a distinct potential outcome and the loss depends only on the factual outcome, i.e., on the outcome associated with the action taken.

\begin{figure*}[t]
\centering
\includegraphics[width=\textwidth]{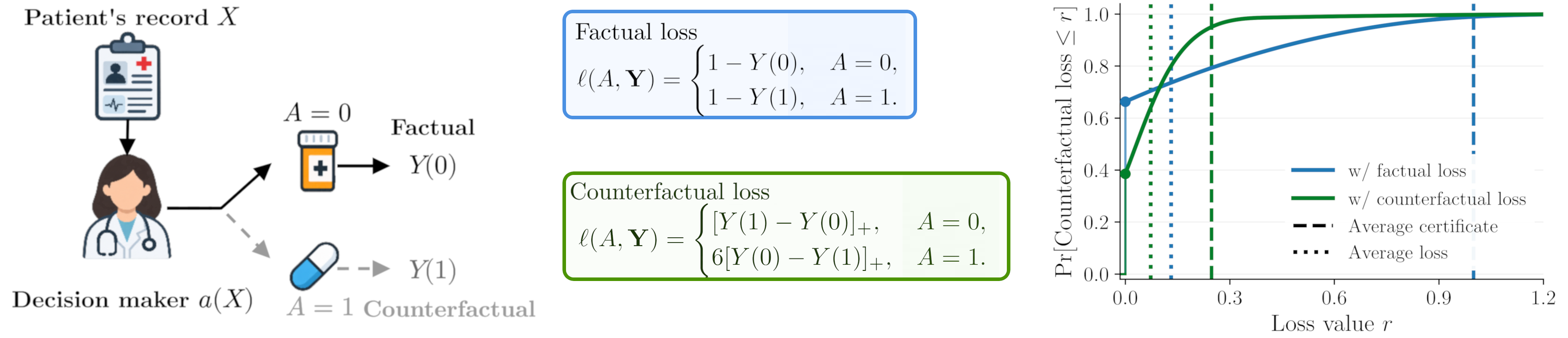}
\caption{Treatment selection under factual and counterfactual losses. \textbf{Left.} A physician observes the patient's record $X$ and selects a treatment $A\in\{0,1\}$. Only the resulting health score $Y(A)$ is observed, with higher scores indicating better health. \textbf{Middle.} Factual and counterfactual losses. The latter penalizes treatment-induced harm more heavily than a missed benefit of the same magnitude. \textbf{Right.} Cumulative distributions of the counterfactual loss under policies optimized for factual (blue) and counterfactual (green) losses. The policy optimized for counterfactual loss incurs large losses less frequently, resulting in a lower average counterfactual loss (dotted lines) and a smaller average certificate (dashed lines).}
\label{fig:toy_example}
\end{figure*}

In many applications, however, assessing the quality of a decision requires comparing the observed outcome with the \emph{counterfactual} outcomes that would have been realized had other actions been taken. As an example, consider the treatment decision illustrated in Figure \ref{fig:toy_example}, in which a physician must decide whether to administer a treatment based on predictions of the patient's response. In this context, a favorable outcome under treatment may still constitute harm if the same patient would have experienced an even better outcome without treatment \citep{richens2022counterfactual}. The \emph{counterfactual loss} in Figure \ref{fig:toy_example} accounts for the asymmetry between treatment-induced harm and missed benefit, penalizing the former more heavily \citep{ben2024policy}.

A fundamental difficulty in counterfactual decision-making is that, for any given unit, one observes only the factual outcome. Under this feedback mechanism, known as \emph{bandit feedback}, the marginal distributions of the potential outcomes may be identifiable, while their joint distribution generally remains unidentified \citep{fan2010sharp,ben2024policy}. Accordingly, statistical guarantees on factual losses \citep{zheng2026prediction} do not generally extend to counterfactual losses. As illustrated in Figure \ref{fig:toy_example}, policies optimized for factual loss may incur large counterfactual losses more frequently than those explicitly optimized for counterfactual loss.

While concurrent work by \citet{jin2026conformalpolicy} focuses on controlling treatment-induced harm for binary treatments and outcomes, we study risk-averse decision-making under bandit feedback for multiple actions and general counterfactual losses (see Appendix \ref{app:related-work} for related work). Our contributions are as follows.

\begin{itemize}[leftmargin=*, itemsep=0pt, topsep=0pt, itemindent=0.85em]
    \item \textbf{Set prediction equivalence.} We extend the equivalence between risk-averse decision-making and prediction set optimization coupled with a min-max action policy, which was established by \citet{kiyani} and \citet{zheng2026prediction} for factual losses, to counterfactual losses under bandit feedback (Section~\ref{sec:regions}).

    \item \textbf{Optimality of marginal evidence merging.} We show, in the oracle setting, that restricting attention to prediction sets obtained by merging marginal e-values or p-values \citep{vovkwang2021,wang2025} entails no loss of optimality. This reduces the optimization over sets for the vector of potential outcomes to one over marginal evidence functions and merging rules, with validity conditions involving only distributions identifiable under bandit feedback (Section~\ref{sec:evidence}).

    \item \textbf{Oracle solution characterization.} For a class of pairwise counterfactual losses, including regret, we derive a tractable characterization of the oracle solution and establish the optimality of suitably designed weighted Bonferroni prediction sets (Section~\ref{sec:known_marginals}).

    \item \textbf{Finite-sample calibration.} We develop an optimize-then-calibrate procedure that leverages conformal prediction to provide finite-sample risk guarantees under arbitrary dependence among potential outcomes (Section~\ref{sec:regret-e-calibration}). We evaluate it on synthetic data and an LLM routing task (Section~\ref{sec:experiments}).
\end{itemize}

\section{Problem Formulation}
\label{sec:model}

We consider counterfactual decision-making under bandit feedback \citep{swaminathan2015counterfactual}. An agent observes a context $X\in\mathcal{X}$ associated with a latent vector of $K$ potential outcomes
\begin{equation}
  \mathbf{Y}=(Y(1),\ldots,Y(K))\in\mathcal{Y}^K,
\end{equation}
which are jointly distributed as $(X,\mathbf{Y})\sim P_{X,\mathbf{Y}}$. Upon observing $X$, the decision maker selects an action $A\in\mathcal{A}=\{1,\ldots,K\}$ and observes the corresponding potential outcome $Y(A)$ (bandit feedback). We further make the standard assumptions of no unmeasured confounding, i.e., $A\perp\!\!\!\perp\mathbf{Y}\mid X$, and positivity, i.e., $\mathbb{P}(A=a\mid X)>0$ almost surely for every $a\in\mathcal{A}$ \citep{imbens2015causal}.

The selected action is evaluated through a \emph{counterfactual loss}
\begin{equation}
  \ell:\mathcal{A}\times\mathcal{Y}^K\longrightarrow[0,L],
\end{equation}
for some $L<\infty$. Of particular interest are pairwise counterfactual losses, which compare the cost of the selected action with that of each alternative (Section \ref{sec:counterfactual-regret}). A canonical example is counterfactual regret $\ell^{\mathrm{reg}}(a,\mathbf{y}) = c_a(y(a))-\min_{a'\in\mathcal{A}}c_{a'}(y(a'))$, where $c_a:\mathcal{Y}\to\mathbb{R}$ denotes the cost function associated with action $a$ \citep{ariu2020regret,vaskov2024no}.

To motivate our formulation, consider first the idealized setting in which the joint distribution $P_{X,\mathbf{Y}}$ is known. Following \citet{kiyani}, given a risk tolerance $\alpha\in(0,1)$, we seek a policy $a:\mathcal{X}\to\mathcal{A}$ and a certificate $\nu:\mathcal{X}\to[0,L]$ solving the \emph{risk-averse decision policy optimization} (RA-DPO) problem
\begin{equation}
  \begin{aligned}
  V^*(\alpha) = \inf_{a(\cdot),\nu(\cdot)} \quad &\mathbb{E}_{P_X}[\nu(X)]\\
  \text{s.t.}\quad & P_{X,\mathbf{Y}} \left[ \ell(a(X),\mathbf{Y})>\nu(X) \right] \le\alpha.
  \end{aligned}
  \label{eq:ra-dpo}
\end{equation}
Under bandit feedback, however, the distribution $P_{\mathrm{obs}}$ of the observed data $(X,A,Y(A))$ identifies only the context marginal $P_X$ and the conditional marginal distributions $\{P_{Y(a)\mid X=x}\}_{a\in\mathcal{A}}$ of the potential outcomes. While these suffice to evaluate the objective in \eqref{eq:ra-dpo}, they are generally insufficient to evaluate the risk constraint. We therefore require this constraint to hold uniformly over all joint distributions compatible with the identified marginals.

To elaborate, for a fixed context $x$, let $\Pi_x$ denote the set of all couplings, i.e., probability measures on $\mathcal{Y}^K$ whose $a$th marginal is $P_{Y(a)\mid X=x}$ for every $a\in\mathcal{A}$. We denote by $\mathcal{P}_{\mathrm{obs}}$ the class of joint distributions of the context and the counterfactual outcomes that are compatible with the observed-data distribution $P_{\mathrm{obs}}$,
\begin{equation}
\begin{aligned}
  \mathcal{P}_{\mathrm{obs}}\hspace{-0.25em}=\hspace{-0.25em}\bigl\{&P_X\widetilde P_{\mathbf{Y}\mid X=x}\hspace{-0.2em}:\hspace{-0.2em}\widetilde P_{\mathbf{Y}\mid X=x}\hspace{-0.25em}\in\hspace{-0.15em}\Pi_x, P_X\text{-a.e.}\hspace{-0.15em}\bigr\}\hspace{-0.1em}.
  \end{aligned}
  \label{eq:identifiedset}
\end{equation}

Requiring the risk constraint in \eqref{eq:ra-dpo} to hold for every compatible joint law in the set $\mathcal{P}_{\mathrm{obs}}$ gives the \emph{robust RA-DPO} (rRA-DPO) problem
\begin{equation}
\begin{aligned}
  V_D(\alpha)=\inf_{a(\cdot),\,\nu(\cdot)}&\mathbb{E}_{P_X}[\nu(X)]\\
  \text{s.t.}\sup_{Q\in\mathcal{P}_{\mathrm{obs}}}&Q\bigl[\ell(a(X),\mathbf{Y})>\nu(X)\bigr] \le\alpha.
  \end{aligned}
  \label{eq:dpo}
\end{equation}
Since the true joint distribution $P_{X,\mathbf{Y}}$ is part of the set $\mathcal{P}_{\mathrm{obs}}$, every feasible solution of problem \eqref{eq:dpo} also satisfies the constraint in the original problem \eqref{eq:ra-dpo}. Thus, rRA-DPO yields a risk guarantee under the unknown ground-truth distribution $P_{X,\mathbf{Y}}$ without requiring the dependence among the potential outcomes to be specified. Moreover, for factual losses $\ell(a,\mathbf{y})=\ell(y(a))$, all distributions in the set $\mathcal{P}_{\mathrm{obs}}$ yield the same violation probability in the constraint of problem \eqref{eq:dpo}, so that problem reduces to the formulation of \citet{zheng2026prediction}.
\section{Prediction Set Representation}
\label{sec:regions}
As a preliminary step, we show that the optimality of prediction sets established by \citet{kiyani} for factual losses extends to the risk-averse counterfactual decision-making problem in \eqref{eq:dpo}.

Specifically, for a given prediction set $C(x)\subseteq\mathcal{Y}^K$, define the set-induced action and certificate as
\begin{align}
  a_C(x)&\in\argmin_{a\in\mathcal{A}}\sup_{\mathbf{y}\in C(x)}\ell(a,\mathbf{y}),\quad\text{and}
  \label{eq:regionaction}\\
  B_C(x)&=\min_{a\in\mathcal{A}}\sup_{\mathbf{y}\in C(x)}\ell(a,\mathbf{y}).
  \label{eq:regiondecision}
\end{align}
We adopt the convention $\sup_{\mathbf{y}\in\varnothing}\ell(a,\mathbf{y})=0$, so that an empty set $C(x)=\varnothing$ has $B_C(x)=0$. The policy $a_C(x)$ in \eqref{eq:regionaction} selects the action that minimizes the worst-case loss over the potential-outcome vectors contained in the set $C(x)$, using a fixed tie-breaking rule. The quantity $B_C(x)$ is the corresponding worst-case loss. Whenever $\mathbf{Y}\in C(X)$, the loss $\ell(a_C(X),\mathbf{Y})$ cannot exceed the worst-case loss $B_C(X)$, and hence robust coverage implies robust risk control.

The \emph{robust risk-averse conformal prediction optimization} (rRA-CPO) problem is
\begin{equation}
  \begin{aligned}
  V_C(\alpha)=\inf_{C}\quad &\mathbb{E}_{P_X}[B_C(X)]\\
  \text{s.t.}\quad &\sup_{Q\in\mathcal{P}_{\mathrm{obs}}}Q\{\mathbf{Y}\notin C(X)\}\le\alpha,
  \end{aligned}
  \label{eq:cpo}
\end{equation}
which is shown next to be equivalent to the rRA-DPO problem \eqref{eq:dpo}.
\begin{theorem}[Decision--region equivalence]
\label{thm:equivalence_CPO}
For every $\alpha\in(0,1)$, the rRA-DPO and rRA-CPO problems have the same optimal value, i.e., $V_D(\alpha)=V_C(\alpha)$. Moreover, any optimal prediction set $C$ induces an optimal policy--certificate pair $(a_C,B_C)$ via \eqref{eq:regionaction}--\eqref{eq:regiondecision}, and any optimal pair $(a,\nu)$ induces the optimal prediction set $C_{a,\nu}(x)=\{\mathbf{y}:\ell(a(x),\mathbf{y})\le\nu(x)\}$.
\end{theorem}
\begin{proof}
See Appendix \ref{app:equivalence_CPO}.
\end{proof}

\section{Marginal Evidence Merging Representation}
\label{sec:evidence}

While the prediction set representation given by rRA-CPO in \eqref{eq:cpo} is optimal, constructing prediction sets over the joint space $\mathcal{Y}^K$ of potential outcomes is challenging under bandit feedback, as the potential outcomes are never jointly observed. In this section, we show that restricting attention to prediction sets $C(x)$ obtained by merging marginal e-values \citep{vovkwang2021,wang2025} entails no loss of optimality. Crucially, the validity of each marginal e-value depends only on the distribution of the observable data $(X,Y(a))$, making it possible to optimize over sets $C(x)$ in \eqref{eq:cpo} even under bandit feedback. An equivalent formulation based on marginal p-values is presented in Appendix \ref{sec:pvalues}.

\subsection{E-Values and E-Merging Functions}

In order to design the set $C(x)$, we assign each potential outcome $y(a)$ a score $e_a(x,y(a))\in[0,\infty]$ based on e-values \citep{ramdas2025hypothesis}.

\begin{definition}[e-function]
Let $P$ be a probability distribution on a measurable space $\mathcal{Z}$. An e-function with respect to distribution $P$ is a measurable map $e:\mathcal{Z}\to[0,\infty]$ satisfying the inequality
\[
  \mathbb{E}_{Z\sim P}[e(Z)]\le1.
\]
Equivalently, $e(Z)$ is an e-variable under distribution $P$ \citep{vovkwang2021}.
\end{definition}

For each action $a\in\mathcal{A}$, we refer to an e-function $e_a:\mathcal{X}\times\mathcal{Y}\to[0,\infty]$ with respect to the marginal distribution $P_{X,Y(a)}$ as a \emph{marginal e-function}. Large values of the statistic $e_a(x,y)$ indicate that the pair $(x,y)$ is atypical under distribution $P_{X,Y(a)}$.

Since the dependence among potential outcomes is generally unidentified under bandit feedback, we seek to combine marginal e-values while preserving validity under arbitrary dependence.

\begin{definition}[e-merging function \citep{vovkwang2021,wang2025}]
An e-merging function is a measurable, coordinatewise nondecreasing map $G:[0,\infty]^K\to[0,\infty]$ such that, for any collection of arbitrarily dependent e-variables $(E_1,\ldots,E_K)$, we have the inequality
\begin{equation}
  \mathbb{E}[G(E_1,\ldots,E_K)]\le1.
  \label{eq:e-merging-property}
\end{equation}
\end{definition}

Given marginal e-functions $e_1,\ldots,e_K$ and an e-merging function $G$, define the joint prediction set
\begin{equation}
  C_{\mathbf{e},G}(x)
  = \{\mathbf{y}: G\bigl(\{e_a(x,y(a))\}_{a=1}^K\bigr)
  <1/\alpha\},
  \label{eq:e-merged-region}
\end{equation}
which includes all potential outcome vectors $\mathbf{y}$ for which the merged e-value $G(\{e_a(x,y(a))\}_{a=1}^K)$ is smaller than $1/\alpha$. Since every distribution $Q\in\mathcal{P}_{\mathrm{obs}}$ shares the same marginal distributions $\{P_{X,Y(a)}\}_{a=1}^K$, the merged e-variable is valid, i.e., it satisfies \eqref{eq:e-merging-property}, under every such $Q$. Hence, by Markov's inequality, the true outcome $\mathbf{Y}$ is in the set \eqref{eq:e-merged-region} with probability at least $1-\alpha$ under every such $Q$, i.e.,
\begin{equation}
  \sup_{Q\in\mathcal{P}_{\mathrm{obs}}}
  Q\{\mathbf{Y}\notin C_{\mathbf{e},G}(X)\}\le\alpha.
  \label{eq:e-merged-validity}
\end{equation}

\subsection{Robust Risk-Averse E-Merging Optimization}

In this subsection, we show that restricting attention to e-merging functions that take the form of extended weighted arithmetic averages \citep{vovkwang2021,wang2025} comes with no loss of optimality. For a weight vector $\mathbf{w}=(w_1,\ldots,w_K)\in\Delta_K$, where $\Delta_K$ denotes the probability simplex in $\mathbb{R}^K$, the corresponding e-merging function is
\begin{equation}
  G_{\mathbf{w}}^{\mathrm{ext}}(\mathbf{e}) =
  \begin{cases}
  +\infty,& \text{if } e_a=+\infty\text{ for some }a,\\
  \displaystyle\sum_{a=1}^K w_ae_a,&\text{otherwise}.
  \end{cases}
  \label{eq:extended-arithmetic-e-merger}
\end{equation}
We denote the induced prediction set as $C_{\mathbf{e},\mathbf{w}}(x) :=C_{\mathbf{e},G_{\mathbf{w}}^{\mathrm{ext}}}(x)$.

With these definitions, we specialize problem \eqref{eq:cpo} by optimizing the set $C$ via the marginal e-functions $(e_1,\dots,e_K)$ and the arithmetic-merger weights $\mathbf{w}$ as
\begin{equation}
\begin{aligned}
  V_E(\alpha)&=\inf_{\substack{\mathbf{e}=(e_1,\ldots,e_K)\\\mathbf{w}\in\Delta_K}} \mathbb{E}_{P_X}[B_{C_{\mathbf{e},\mathbf{w}}}(X)]\\
  &\text{s.t.}\quad\mathbb{E}_{P_{X,Y(a)}}[e_a(X,Y(a))]\le1, a\in\mathcal{A}.
  \end{aligned}
  \label{eq:core-evidence-value}
\end{equation}

We refer to this problem as \emph{robust risk-averse e-merging optimization} (rRA-eMO). The rRA-eMO formulation of the risk-averse decision-making problem is particularly useful under bandit feedback because all the quantities appearing in it depend only on the context $X$ and on the factual outcome $Y(a)$ of a single action $a$, making estimation feasible from observed data. By the e-merging property \eqref{eq:e-merged-validity}, every admissible solution of rRA-eMO induces a feasible solution for rRA-CPO, yielding the inequality $V_C(\alpha)\le V_E(\alpha)$. The following theorem establishes that, in fact, the respective optimal values are equal, i.e., the two problems are equivalent.

\begin{theorem}[Oracle evidence-merging equivalence]
\label{thm:core-evidence}
For every $\alpha\in(0,1)$, the rRA-DPO, rRA-CPO, and rRA-eMO problems have the same optimal value, i.e., $V_D(\alpha)=V_C(\alpha)=V_E(\alpha)$. Moreover, any optimal pair $(\mathbf{e},\mathbf{w})$ for rRA-eMO induces an optimal prediction set $C_{\mathbf{e},\mathbf{w}}$ for rRA-CPO. Conversely, any optimal prediction set for rRA-CPO yields optimal marginal e-functions and merging weights for rRA-eMO.
\end{theorem}
\begin{proof}
See Appendices~\ref{app:core-evidence} and~\ref{app:evidence-duality}.
\end{proof}

\section{Pairwise Counterfactual Losses}
\label{sec:counterfactual-regret}

\begin{figure*}[t]
\centering
\includegraphics[width=0.8\textwidth]{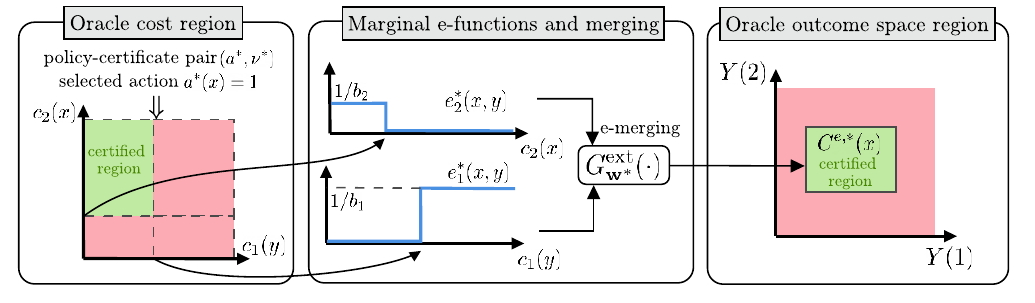}
\caption{Oracle rRA-eMO for two actions at a fixed context. \textbf{Left:} the certified cost region induced by the oracle policy--certificate pair and the maximizing threshold. \textbf{Middle:} the marginal e-functions and their merger. \textbf{Right: }the resulting prediction region in outcome space.}
\label{fig:oracle-rra-emo}
\end{figure*}

In this section, we specialize the rRA-eMO problem \eqref{eq:core-evidence-value} to pairwise losses that compare the cost of the selected action $a$ with the potential cost of each alternative $a'\ne a$. This class includes counterfactual regret as well as weighted, asymmetric, and relative regret variants \citep{bell1982regret,tetenov2012statistical,kouvelis2013robust}.

Let $Z_a=c_a(Y(a))\in\mathcal{Z}_a$ denote the cost associated with action $a$. Given pairwise comparison functions $h_{aa'}:\mathcal{Z}_a\times\mathcal{Z}_{a'}\to\mathbb{R}$, we specifically consider counterfactual losses of the form
\begin{equation}
  \ell(a,\mathbf{Y})=\max\left\{0,\max_{a'\ne a}h_{aa'}(Z_a,Z_{a'})\right\}.
  \label{eq:pairwise-loss}
\end{equation}
More precisely, we assume that each cost function $c_a$ is continuous and takes values in a compact interval $\mathcal{Z}_a=[\underline z_a,\overline z_a]$, and each comparison function $h_{aa'}$ is continuous, nondecreasing in its first argument, and nonincreasing in its second argument. That is, a higher cost for the selected action $a$ cannot reduce the loss, and a higher cost for an alternative $a'$ cannot increase it. For example, taking $h_{aa'}(v,u)=v-u$ recovers the conventional counterfactual regret.

\subsection{Oracle Solution with Known Marginals}
\label{sec:known_marginals}

Assume that the context distribution $P_X$ and the conditional marginals $P_{Y(a)\mid X}$ are known. We first outline the oracle solution, which is obtained in three steps illustrated in Figure~\ref{fig:oracle-rra-emo}. (\emph{i})~For each context $x$, action $a$, and certificate $\nu$, we compute the largest probability that the loss $\ell(a,\mathbf{Y})$ exceeds the certificate $\nu$ over all couplings of the potential outcomes. (\emph{ii})~By optimizing the allocation of the failure budget $\alpha$ across contexts, we obtain the optimal policy--certificate pair $(a^*(x),\nu^*(x))$ of rRA-DPO. (\emph{iii})~We convert $(a^*,\nu^*)$ into marginal e-functions, given by normalized indicators of threshold violations, and into merging weights proportional to the marginal violation probabilities. 

\paragraph{Step (\emph{i}): Worst-case failure probability} For a given context $x$, action $a$ and certificate $\nu\ge0$, let $F_{a,x}(z)=\mathbb{P}\{Z_a\le z\mid X=x\}$ denote the conditional cost CDF and define, for each alternative action $a'\ne a$, the marginal comparison failure probability
\begin{equation}
  T_{aa'}(z,\nu\mid x)=\mathbb{P}\{h_{aa'}(z,Z_{a'})>\nu\mid X=x\}.
  \label{eq:pairwise-marginal-failure}
\end{equation}
We are interested in the worst-case conditional failure probability
\begin{equation}
  \rho_{a,x}(\nu)=\sup_{\pi\in\Pi_x}\pi\{\ell(a,\mathbf{Y})>\nu\}.
  \label{eq:worst-case-reg-fail}
\end{equation}

By monotonicity of the pairwise comparison functions, for any $z\in\mathcal{Z}_a$, the loss can exceed $\nu\ge0$ only if $Z_a>z$ or $h_{aa'}(z,Z_{a'})>\nu$ for some $a'\ne a$. A union bound therefore gives
\begin{equation}
  \rho_{a,x}(\nu)\le 1-F_{a,x}(z)+\sum_{a'\ne a}T_{aa'}(z,\nu\mid x).
  \label{eq:union-bound}
\end{equation}
The following proposition establishes that the bound \eqref{eq:union-bound}, minimized over $z$ and capped at one, is sharp, generalizing the classical Makarov bound \citep{makarov1982} and reducing the optimization over couplings to a scalar threshold search.

\begin{proposition}
\label{prop:general-regret}
For the loss in \eqref{eq:pairwise-loss}, any action $a\in\mathcal{A}$, and any certificate $\nu\ge0$,
\begin{equation}
  \rho_{a,x}(\nu)=1-\max_{z\in\mathcal{Z}_a} \left[F_{a,x}(z)-\sum_{a'\ne a}T_{aa'}(z,\nu\mid x)\right]_+.
  \label{eq:general-regret-tail}
\end{equation}
\end{proposition}
\begin{proof}
See Appendix \ref{app:general-regret}.
\end{proof}

\paragraph{Step (\emph{ii}): Oracle policy and certificate} Proposition \ref{prop:general-regret} allows us to find the smallest certificate $\nu$ attainable at each context $x$ for a given conditional failure tolerance $t$, i.e., such that $\rho_{a,x}(\nu)\le t$ for some action $a$. Following \citet{kiyani}, we then optimize the allocation $t(x)$ across contexts in order to minimize the average such certificate under the overall failure budget $\alpha$. For nonatomic distributions $P_X$, the scalar Lagrangian formulation of this problem in Appendix \ref{app:regret-oracle-construction} yields an optimal pair $(a^*(x),\nu^*(x))$ for rRA-DPO, which is used to construct the optimal marginal e-functions and merging weights.

\paragraph{Step (\emph{iii}): Oracle e-functions and weights} We consider $\rho_{a^*(x),x}(\nu^*(x))<1$ and defer the remaining case to Appendix~\ref{app:regret-oracle-e-details}. A maximizer $z^*(x)$ of \eqref{eq:general-regret-tail} at $(a^*(x),\nu^*(x))$ defines a rectangle in cost space on which the loss is at most $\nu^*(x)$ (Figure~\ref{fig:oracle-rra-emo}, left). The following indicators record violations of its constraints:
\begin{equation}
\begin{aligned}
  f_a^*(x,y)\hspace{-0.25em}=\hspace{-0.25em}\begin{cases}\hspace{-0.2em} \mathbf{1}\{c_a(y)>z^*(x)\},&\hspace{-0.1em}a=\hspace{-0.1em}a^*\hspace{-0.1em}(x)\hspace{-0.05em},\\
 \hspace{-0.2em} \mathbf{1}\{h_{a^*(x),a}(z^*(x),c_a(y))\hspace{-0.25em}>\hspace{-0.2em}\nu^*(x)\hspace{-0.1em}\},\hspace{-0.6em}&a\hspace{-0.1em}\ne \hspace{-0.1em}a^*\hspace{-0.1em}(x)\hspace{-0.05em}.
    \end{cases}
  \end{aligned}
  \label{eq:regret-oracle-indicators}
\end{equation}
The oracle marginal e-functions are the all-or-nothing e-values $e_a^*=f_a^*/b_a$ \citep{ramdas2025hypothesis}, obtained by normalizing each indicator by its marginal failure probability $b_a=\mathbb{E}[f_a^*(X,Y(a))]$, and the oracle weights are $w_a^*=b_a/S$, with $S=\sum_a b_a$. By Proposition~\ref{prop:general-regret}, the conditional expectations of the indicators sum to the worst-case failure probability of $a^*(x)$, so the feasibility of $(a^*,\nu^*)$ gives $S\le\alpha$. Hence, as illustrated in the middle panel of Figure\nobreakspace{}\ref{fig:oracle-rra-emo}, a single violation raises the merged e-value to at least $1/S\ge1/\alpha$, and the resulting prediction set, shown in the right panel, consists of all outcome vectors with no violation,
\begin{equation}
  C^{\mathrm{e},*}(x):=C_{\mathbf{e}^*,\mathbf{w}^*}(x)
  =\prod_{a=1}^K\{y\in\mathcal{Y}:f_a^*(x,y)=0\}.
  \label{eq:regret-oracle-merged}
\end{equation}
The policy--certificate pair induced by $C^{\mathrm{e},*}$ through \eqref{eq:regionaction}--\eqref{eq:regiondecision} is optimal for rRA-DPO (Appendix~\ref{app:regret-oracle-e-details}, which also covers the degenerate cases).

The product structure of \eqref{eq:regret-oracle-merged} reflects that of the weighted Bonferroni correction \cite{bonferroni1936teoria}. Given weights $\mathbf{w}\in\Delta_K$, a weighted Bonferroni prediction set is the Cartesian product of marginal prediction sets with miscoverage probabilities at most $\alpha w_a$. By the union bound, the resulting set has coverage at least $1-\alpha$ under arbitrary dependence among potential outcomes.

Since $b_a\leq\alpha w_a^*$ for every action $a$, the oracle region in \eqref{eq:regret-oracle-merged} is itself a weighted Bonferroni prediction set. Hence, for pairwise counterfactual losses, restricting attention to suitably designed weighted Bonferroni prediction sets entails no loss of optimality. The corresponding marginal p-value construction is given in Appendix~\ref{app:rRA-pMO_regret}.

\subsection{Finite-Sample Marginal Calibration}
\label{sec:regret-e-calibration}

The oracle rRA-eMO construction relies on the context distribution $P_X$ and the conditional marginals $P_{Y(a)\mid X}$, which are generally unknown. We now develop an optimize-then-calibrate procedure that approximates the oracle solution, while providing finite-sample risk guarantees. Specifically, we first use training data to fit the marginal scores and merging weights, and then apply weighted split conformal calibration \citep{tibshirani} to obtain valid marginal e-functions. While the proposed scores exploit the structure of pairwise counterfactual losses, the validity guarantee holds for any bounded measurable loss and any marginal scores and weights fitted independently of the calibration and test data. The equivalent p-value construction is given in Appendix \ref{app:regret-calibration_p_values}.

\paragraph{Fitting phase} Using design data independent of the final calibration sample and target observation, fit the conditional marginals and solve the plug-in version of \eqref{eq:regret-coverage-allocation}. This gives a fitted action $\widehat a(x)$, certificate $\widehat\nu(x)$, and maximizing threshold $\widehat z(x)$ from \eqref{eq:general-regret-tail}. Based on these quantities, we mirror the oracle rRA-eMO construction using the fitted signed boundary scores
\begin{equation}
  \widehat s_a(x,y)=
  \begin{cases}
  c_a(y)-\widehat z(x),&a=\widehat a(x),\\
  h_{\widehat a(x),a}(\widehat z(x),c_a(y))-\widehat\nu(x),&a\ne\widehat a(x),
  \end{cases}
  \label{eq:regret-e-signed-scores}
\end{equation}

and the corresponding violation indicator function by $\widehat f_a(x,y)=\mathbf{1}\{\widehat s_a(x,y)>0\}$. Using the estimated marginals, we define the marginal failure contributions and the fitted merger weights of each action $a$ as
\begin{equation}
  \widehat b_a=\widehat{\mathbb{E}}\!\left[\widehat f_a(X,Y(a))\right],\qquad \widehat w_a=\widehat b_a/\widehat S,
  \label{eq:regret-e-fitted-contributions}
\end{equation}
where $\widehat S=\sum_a\widehat b_a$, the expectation is evaluated using the fitted marginals, and $\widehat w_a=1/K$ if $\widehat S=0$.

Replacing the oracle quantities by their fitted counterparts in the rRA-eMO construction above gives the fitted e-functions $\widehat{\mathbf{e}}^{\mathrm{fit}}$. If $\widehat S\le\alpha$, the resulting fitted prediction region is
\begin{equation}
  \widehat C(x):=C_{\widehat{\mathbf{e}}^{\mathrm{fit}},\widehat{\mathbf{w}}}(x)
  =\prod_{a=1}^K\{y\in\mathcal{Y}:\widehat s_a(x,y)\le0\}.
  \label{eq:regret-fitted-arithmetic-region}
\end{equation}
Estimation error can invalidate the fitted region $\widehat C(x)$. We therefore calibrate its boundaries while keeping the scores and weights fixed.

\paragraph{Calibration phase} Let $\mathcal{D}_{\mathrm{cal}}=\{(X_i,A_i,Y_i)\}_{i=1}^{n_{\mathrm{cal}}}$ be an independent i.i.d.\ sample satisfying the assumptions of Section \ref{sec:model}, with known propensities $\pi_a(x)=\mathbb P(A_i=a\mid X_i=x)$. For $I_a=\{i:A_i=a\}$, we correct the shift from $P_{X\mid A=a}$ to $P_X$ using the importance weights
\begin{equation}
  q_a(x)=\frac{dP_X}{dP_{X\mid A=a}}(x)=\frac{\mathbb{P}(A_i=a)}{\pi_a(x)}
  \label{eq:regret-e-calibration-weights}
\end{equation}
For a target context $x$, the weighted empirical score distribution is given by
\begin{equation}
  \widehat H_{a,x} =\frac{\sum_{i\in I_a}q_a(X_i)\delta_{\widehat s_a(X_i,Y_i)}+q_a(x)\delta_{+\infty}} {\sum_{i\in I_a}q_a(X_i)+q_a(x)},
  \label{eq:weighted_score_distribution}
\end{equation}
where $\delta_s$ is a point mass at $s$. Let $\mathcal{Q}_\beta(H)$ denote the lower $\beta$-quantile of $H$. For $\widehat w_a>0$, define the calibrated marginal e-function as
\begin{equation}
  e_a^{\mathrm{cal}}(x,y)=\frac{\mathbf{1}\{\widehat s_a(x,y)>\mathcal{Q}_{1-\alpha\widehat w_a}(\widehat H_{a,x})\}}{\alpha\widehat w_a}.
  \label{eq:regret-calibrated-efunctions}
\end{equation}
Conditional on the fitted design, weighted conformal coverage under covariate shift \citep{tibshirani,leicandes} gives
\begin{equation}
  \mathbb{P}\{\widehat s_a(X,Y(a))>\mathcal{Q}_{1-\alpha\widehat w_a}(\widehat H_{a,X})\}\le\alpha\widehat w_a,
  \label{eq:regret-calibrated-e-validity}
\end{equation}
where the probability averages over the calibration sample and an independent $(X,Y(a))$. For $\widehat w_a=0$, set $e_a^{\mathrm{cal}}\equiv0$. With the fitted weights $\widehat{\mathbf{w}}$, the extended arithmetic merger yields the region $C_\alpha^{\mathrm{e},\mathrm{cal}}(x):=C_{\mathbf{e}^{\mathrm{cal}},\widehat{\mathbf{w}}}(x)$, given by
\begin{equation}
  C_\alpha^{\mathrm{e},\mathrm{cal}}(x)=\bigcap_{a:\widehat w_a>0}\{\mathbf{y}:\widehat s_a(x,y(a))\le\mathcal{Q}_{1-\alpha\widehat w_a}(\widehat H_{a,x})\}.
  \label{eq:regret-calibrated-e-region}
\end{equation}
Calibration thus replaces the zero threshold for each active score by its weighted empirical quantile. The induced policy and certificate are obtained from \eqref{eq:regionaction}--\eqref{eq:regiondecision} with $C=C_\alpha^{\mathrm{e},\mathrm{cal}}$ as
\begin{equation}
 (a_{\mathrm{e},\mathrm{cal}},\nu_{\mathrm{e},\mathrm{cal}})=(a_C,B_C).
 \label{eq:regret-calibrated-e-decision}
\end{equation}
As shown in the following proposition, the calibrated policy--certificate pair is valid.

\begin{proposition}[Finite-sample validity]
\label{prop:regret-calibrated-e-validity}
The calibrated policy--certificate pair in \eqref{eq:regret-calibrated-e-decision} satisfies, conditional on the fitted design,
\begin{equation}
  \sup_{Q\in\mathcal{P}_{\mathrm{obs}}}
  \mathbb{P}\bigl\{\ell(a_{\mathrm{e},\mathrm{cal}}(X),\mathbf{Y})
  >\nu_{\mathrm{e},\mathrm{cal}}(X)\bigr\}\le\alpha,
  \label{eq:regret-calibrated-e-guarantee}
\end{equation}
where the probability is over the calibration data and an independent test sample $(X,\mathbf{Y})\sim Q$.
\end{proposition}
\begin{proof}
The calibrated region \eqref{eq:regret-calibrated-e-region} coincides with the weighted-Bonferroni region of Appendix~\ref{app:regret-calibration_p_values}, so the result follows from Proposition~\ref{prop:regret-calibrated-validity}.
\end{proof}

\begin{figure*}[t]
\centering
\includegraphics[width=0.93\textwidth]{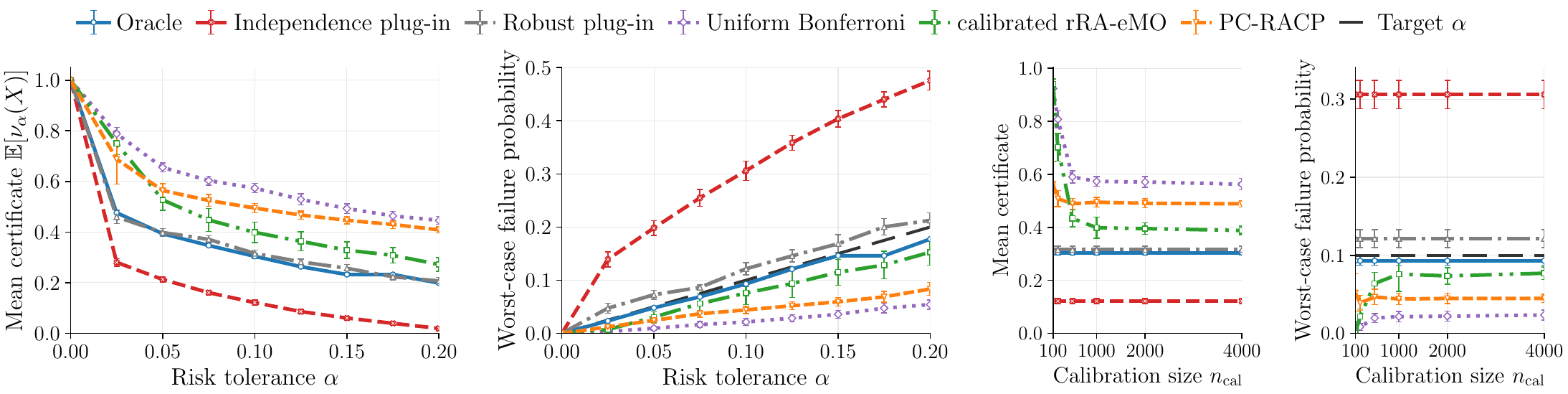}
\caption{\textbf{Left and center:} mean certificate and worst-case certificate-violation probability versus $\alpha$, with $n_{\mathrm{cal}}=1000$. \textbf{Right:} the same metrics versus calibration sample size at $\alpha=0.1$. Curves average ten independent repetitions; error bars are $\pm1.96$ Monte Carlo standard errors. The dashed black line marks the risk target.}
\label{fig:synthetic}
\end{figure*}

\section{Experiments}
\label{sec:experiments}
We now evaluate the proposed calibrated rRA-eMO solution on synthetic data and a real-world LLM routing task.\footnote{Code is available at \url{https://github.com/MatteoEURECOM/risk-averse-counterfactual-decision-making}.}

\subsection{Benchmarks}
We compare calibrated rRA-eMO with five baselines. \emph{Oracle} solves the robust allocation problem \eqref{eq:regret-coverage-allocation} using the true conditional marginals. \emph{Independence plug-in} solves the decision problem using estimated conditional marginals under the assumption of conditional independence among potential outcomes. \emph{Robust plug-in} accounts for all couplings of the estimated marginals; it corresponds to the fitted region \eqref{eq:regret-fitted-arithmetic-region} before calibration. \emph{Uniform Bonferroni} constructs two-sided marginal intervals via weighted split conformal prediction, allocating a failure probability of $\alpha/K$ to each action. \emph{Policy-Coupled Risk-Averse Conformal Prediction (PC-RACP)} \citep{zheng2026prediction} jointly learns a policy and a certificate for the selected action's factual cost via weighted conformal calibration. For nonnegative costs, this certificate also bounds absolute counterfactual regret, but it requires rescaling to bound relative regret.

\subsection{Synthetic Data}
\label{sec:synthetic}

\paragraph{Setting} We consider a contextual decision problem with three actions $\mathcal{A}=\{1,2,3\}$ and a scalar context $X\sim\operatorname{Unif}[0,1]$. For each context $x$ and action $a\in\mathcal{A}$, the conditional outcome distribution is Beta, with common concentration parameter $\kappa=8$ and context- and action-dependent mean $\mu_a(x)$. Specifically, for each action
\[
  \begin{gathered}
  Y(a)\mid X=x\sim\operatorname{Beta}\bigl(\kappa\mu_a(x),\kappa(1-\mu_a(x))\bigr),\\
  \mu_a(x)=0.5+0.3\sin\!\left(2\pi\left(x+a/3\right)\right).
  \end{gathered}
\]
We use the cost function $c_a(y)=y$, giving counterfactual regret $Y(a)-\min_{a'\in\mathcal{A}}Y(a')$. Actions are logged using a context-dependent softmax policy with $20\%$ uniform exploration.

\begin{figure*}[t]
\centering
\includegraphics[width=0.93\textwidth]{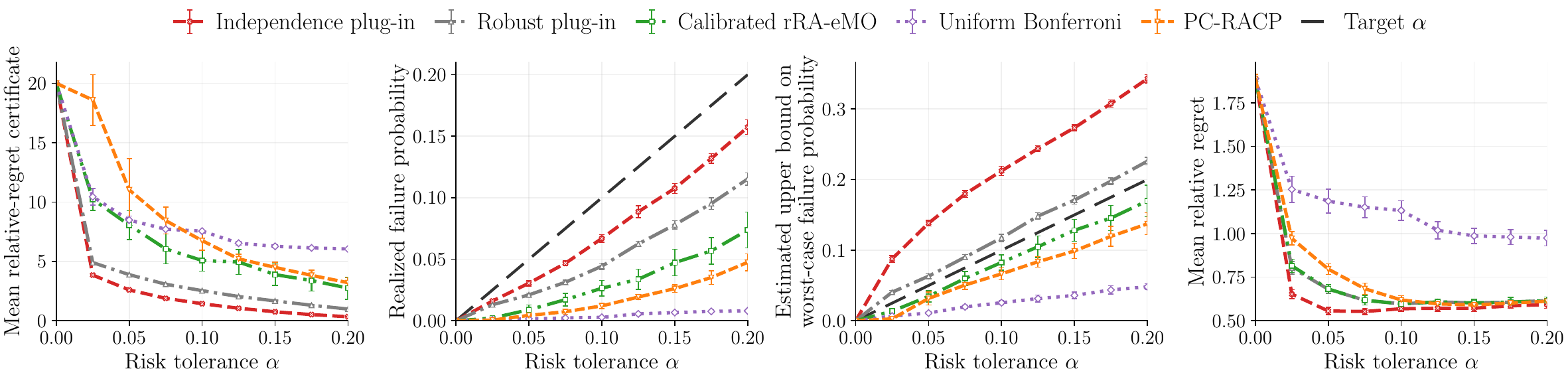}
\caption{LLM routing on SPROUT. From left to right, mean certificate, realized violation probability, estimated upper bound on the worst-case violation probability, and mean relative regret. Dashed black lines indicate the risk tolerance $\alpha$. Curves average ten repetitions with resampled prompts and logging actions. Error bars show $\pm1.96$ standard errors across repetitions.}
\label{fig:llm-routing}
\end{figure*}

\paragraph{Results} We estimate the conditional marginal CDFs from $n_{\mathrm{tr}}=1000$ logged observations using $k$-nearest neighbors with $k=40$, and optimize the policy over $n_{\mathrm{fit}}=200$ independent design contexts. Unless stated otherwise, we set $n_{\mathrm{cal}}=1000$ and $\alpha=0.1$.

The two leftmost panels of Figure \ref{fig:synthetic} show the mean certificate and worst-case violation probability as $\alpha$ varies from zero to $0.2$. While the plug-in methods generally yield the smallest certificates, both violate the prescribed risk constraint. At $\alpha=0.1$, their worst-case violation probabilities are $0.306$ (independence) and $0.121$ (robust).

Among the methods providing valid risk certificates, at  $\alpha=0.1$, calibrated rRA-eMO achieves a mean certificate of $0.399$, compared to $0.573$ for Uniform Bonferroni and $0.495$ for PC-RACP, approaching the oracle benchmark of $0.304$.

The two rightmost panels illustrate the effect of the calibration sample size at $\alpha=0.1$. With only 100 calibration observations, both calibrated rRA-eMO and Uniform Bonferroni are highly conservative. As $n_{\mathrm{cal}}$ increases, calibrated rRA-eMO yields smaller certificates while maintaining the prescribed risk level on average. At $n_{\mathrm{cal}}=4000$, its mean certificate decreases to $0.388$, compared to $0.563$ for Uniform Bonferroni. A gap to the oracle remains, however, as the training and design sample sizes are held fixed.

\subsection{LLM Routing}
\label{sec:llm-routing}

\paragraph{Setting} Given a prompt, an LLM router selects one of $K$ candidate models whose response quality and monetary cost vary across prompts. Under bandit feedback, only the selected model's quality and cost are observed, precluding direct evaluation of counterfactual regret. Our goal is to learn a routing policy and a certificate controlling its probability of incurring large relative regret.

We instantiate this problem using the OpenHermes subset of the SPROUT benchmark \citep{somerstep2025carrot}, which contains 19,340 distinct prompts. The router chooses among $K=3$ models: GPT-4o, Granite 3 2B Instruct, and Llama 3 405B Instruct. Let $q_a\in[0,1]$ denote model $a$'s quality score and let $d_a$ denote its monetary cost. We define the potential cost of model $a$ as $Z_a=0.75(1-q_a)+0.25\min\{d_a/s,1\}$ where $s$ is the $95$th percentile of the monetary costs over the fitting prompts and the three selected models. We consider the relative counterfactual loss
\begin{equation}
  \ell(a,\mathbf{Y})=\frac{Z_a-\min_{a'\in\mathcal{A}}Z_{a'}}{\min_{a'\in\mathcal{A}}Z_{a'}+\epsilon}, \qquad \epsilon=0.05.
  \label{eq:llm-routing-relative-regret}
\end{equation}
This loss measures the excess cost relative to the best model for the same prompt, with $\epsilon$ ensuring numerical stability. It belongs to the pairwise class in \eqref{eq:pairwise-loss}, with $h_{aa'}(v,u)=(v-u)/(u+\epsilon)$. Since $\ell(a,\mathbf{Y})\le Z_a/\epsilon$, we obtain a valid relative-regret certificate for PC-RACP by dividing its factual-cost certificate by $\epsilon$.

The context $X$ combines a prompt embedding with structural features, and actions are logged by a prompt-dependent policy with uniform exploration (details in Appendix~\ref{app:additional-experiments}).

\paragraph{Results} Figure \ref{fig:llm-routing} reports the mean certificate, realized violation probability, an estimated upper bound on the worst-case violation probability, and mean relative regret as $\alpha$ varies from $0$ to $0.2$. Results are averaged over ten repetitions, each using $n_{\mathrm{tr}}=10000$ training prompts to estimate the conditional marginal CDFs via $k$-nearest neighbors with $k=50$, $n_{\mathrm{cal}}=2000$ prompts for calibration, and $n_{\mathrm{te}}=2000$ prompts for testing. Since the true conditional marginals are unknown, an oracle benchmark is unavailable. At $\alpha=0$, all methods select the same action and yield the trivial certificate of $1/\epsilon=20$.

As in the synthetic experiment, the plug-in methods yield the smallest certificates. In this case, however, their realized violation probabilities remain below the prescribed risk tolerance on average for all $\alpha>0$ considered, despite the lack of finite-sample validity guarantees. At $\alpha=0.1$, the independence and robust plug-ins achieve mean certificates of $1.438$ and $2.537$, with realized violation probabilities of $0.067$ and $0.044$, respectively. Importantly, these violation probabilities are evaluated under the observed joint distribution of potential outcomes and may be larger under other compatible couplings.

To estimate an upper bound on the worst-case violation probability, we adapt the approach of \citet{jin2026conformalpolicy}, and evaluate the union bound in \eqref{eq:union-bound} using the fitted marginals ( see Appendix~\ref{app:additional-experiments}). For both uncalibrated plug-ins, the estimated upper bounds exceed $\alpha$ at every positive risk tolerance considered. At $\alpha=0.1$, they are $0.212$ and $0.117$ for the independence and robust plug-ins, respectively, compared with $0.083$ for calibrated rRA-eMO.

Among the methods providing finite-sample guarantees, calibrated rRA-eMO generally yields smaller certificates than PC-RACP. The benefits of directly targeting relative counterfactual regret are particularly apparent at low risk tolerances. At $\alpha=0.05$, calibrated rRA-eMO achieves a mean relative regret of $0.683$, compared to $0.796$ for PC-RACP and $1.187$ for Uniform Bonferroni. These differences in performance reflect distinct routing policies, as illustrated in Figure~\ref{fig:llm-routing-frequencies} in Appendix~\ref{app:additional-experiments}. As $\alpha$ increases, the performance gap between calibrated rRA-eMO and PC-RACP narrows, while Uniform Bonferroni consistently incurs the largest mean relative regret.

\section{Conclusion}
In this work, we have studied risk-averse counterfactual decision-making under bandit feedback and shown that optimal decisions can be obtained by merging marginal e-values or p-values. For pairwise counterfactual losses, we have characterized the oracle solution and developed an optimize-then-calibrate procedure with finite-sample risk guarantees. Experiments on synthetic data and LLM routing demonstrate the benefits of tailoring prediction sets to the counterfactual loss of interest.

Future work may extend the proposed framework to conditional risk guarantees \cite{gibbs2025conformal} and sequential counterfactual decision-making \cite{zenati23a}, and exploit partial knowledge of the dependence among potential outcomes to obtain tighter certificates \cite{callaway2021bounds}.

\section*{Impact Statement}
This work aims to improve the reliability of data-driven decisions when their consequences are evaluated relative to counterfactual outcomes. The proposed framework may benefit applications in which adverse outcomes carry substantial costs, such as personalized treatment selection. The guarantees established in this work are marginal over the target population and do not ensure protection for individuals or specific subpopulations. Their application also relies on assumptions concerning the data-generating process that should be carefully assessed before deployment.

\section*{AI Disclosure Statement}
We used generative AI tools to explore mathematical derivations, suggest intermediate proof steps, and improve the presentation of proofs. The authors independently verified the mathematical arguments and wrote the final theorem statements, derivations, and proofs. Generative AI tools were also used to assist in writing and debugging portions of the experimental code. All AI-generated code was reviewed, tested, and modified by the authors as necessary. The authors take full responsibility for the correctness of the mathematical arguments, the implementation, and the reported experimental results.

\bibliographystyle{icml2027}

\bibliography{biblio}

@inproceedings{somerstep2025carrot,
title={{CARROT}: A Cost Aware Rate Optimal Router},
author={Seamus Somerstep and Felipe Maia Polo and Allysson Flavio Melo de Oliveira and Prattyush Mangal and M{\'\i}rian Silva and Onkar Bhardwaj and Mikhail Yurochkin and Subha Maity},
booktitle={ICLR 2025 Workshop on Foundation Models in the Wild},
year={2025},
}

@inproceedings{kiyani,
  title = 	 {Decision Theoretic Foundations for Conformal Prediction: Optimal Uncertainty Quantification for Risk-Averse Agents},
  author =       {Kiyani, Shayan and Pappas, George J. and Roth, Aaron and Hassani, Hamed},
  booktitle = 	 {Proceedings of the 42nd International Conference on Machine Learning},
  pages = 	 {30943--30965},
  year = 	 {2025},
  volume = 	 {267},
  series = 	 {Proceedings of Machine Learning Research},
  publisher =    {PMLR},
  }

@article{vovkwang2021,
  title={E-values: Calibration, combination and applications},
  author={Vovk, Vladimir and Wang, Ruodu},
  journal={The Annals of Statistics},
  volume={49},
  number={3},
  pages={1736--1754},
  year={2021},
  publisher={Institute of Mathematical Statistics}
}

@article{wang2025,
  title={The only admissible way of merging arbitrary e-values},
  author={Wang, Ruodu},
  journal={Biometrika},
  volume={112},
  number={2},
  year={2025},
  publisher={Oxford University Press}
}

@inproceedings{tibshirani,
 author = {Tibshirani, Ryan J and Foygel Barber, Rina and Cand{\`e}s, Emmanuel and Ramdas, Aaditya},
 booktitle = {Advances in Neural Information Processing Systems},
 title = {Conformal Prediction Under Covariate Shift},
 volume = {32},
 year = {2019}
}

@article{leicandes,
  title={Conformal inference of counterfactuals and individual treatment effects},
  author={Lei, Lihua and Cand{\`e}s, Emmanuel J},
  journal={Journal of the Royal Statistical Society Series B: Statistical Methodology},
  volume={83},
  number={5},
  pages={911--938},
  year={2021},
  publisher={Oxford University Press}
}

@article{kellerer1984,
  title={Duality theorems for marginal problems},
  author={Kellerer, Hans G},
  journal={Zeitschrift f{\"u}r Wahrscheinlichkeitstheorie und verwandte Gebiete},
  volume={67},
  number={4},
  pages={399--432},
  year={1984},
  publisher={Springer}
}

@article{aumann1965,
  title={Integrals of set-valued functions},
  author={Aumann, Robert J},
  journal={Journal of Mathematical Analysis and Applications},
  volume={12},
  number={1},
  pages={1--12},
  year={1965},
  publisher={Academic Press}
}

@article{makarov1982,
  title={Estimates for the distribution function of a sum of two random variables when the marginal distributions are fixed},
  author={Makarov, G.D.},
  journal={Theory of Probability \& Its Applications},
  volume={26},
  number={4},
  pages={803--806},
  year={1982},
  publisher={SIAM}
}

@inproceedings{tsiourvas2026causal,
  title={Causal {LLM} routing: End-to-end regret minimization from observational data},
  author={Tsiourvas, Asterios and Sun, Wei and Perakis, Georgia},
  booktitle={Advances in Neural Information Processing Systems},
  volume={38},
  pages={37289--37314},
  year={2025}
}

@article{ben2024policy,
  title={Policy learning with asymmetric counterfactual utilities},
  author={Ben-Michael, Eli and Imai, Kosuke and Jiang, Zhichao},
  journal={Journal of the American Statistical Association},
  volume={119},
  number={548},
  pages={3045--3058},
  year={2024},
  publisher={Taylor \& Francis}
}

@inproceedings{ariu2020regret,
  title={Regret in online recommendation systems},
  author={Ariu, Kaito and Ryu, Narae and Yun, Se-Young and Prouti{\`e}re, Alexandre},
  booktitle={Advances in Neural Information Processing Systems},
  volume={33},
  pages={21141--21150},
  year={2020}
}

@inproceedings{richens2022counterfactual,
  title={Counterfactual harm},
  author={Richens, Jonathan and Beard, Rory and Thompson, Daniel H},
  booktitle={Advances in Neural Information Processing Systems},
  volume={35},
  pages={36350--36365},
  year={2022}
}

@inproceedings{vaskov2024no,
  title={Do no harm: A counterfactual approach to safe reinforcement learning},
  author={Vaskov, Sean and Schwarting, Wilko and Baker, Chris},
  booktitle={6th Annual Learning for Dynamics \& Control Conference},
  pages={1675--1687},
  year={2024},
  organization={PMLR}
}

@article{zheng2026prediction,
  title={Prediction Sets for Counterfactual Decisions: Coverage, Optimality, and Conformal Prediction},
  author={Zheng, Yurui and Jin, Ying},
  journal={arXiv preprint arXiv:2607.02206},
  year={2026}
}

@article{bell1982regret,
  title={Regret in decision making under uncertainty},
  author={Bell, David E},
  journal={Operations Research},
  volume={30},
  number={5},
  pages={961--981},
  year={1982},
  publisher={Informs}
}

@article{tetenov2012statistical,
  title={Statistical treatment choice based on asymmetric minimax regret criteria},
  author={Tetenov, Aleksey},
  journal={Journal of Econometrics},
  volume={166},
  number={1},
  pages={157--165},
  year={2012},
  publisher={Elsevier}
}

@book{kouvelis2013robust,
  title={Robust discrete optimization and its applications},
  author={Kouvelis, Panos and Yu, Gang},
  year={2013},
  publisher={Springer Science \& Business Media}
}

@article{lindemann2023safe,
  title={Safe planning in dynamic environments using conformal prediction},
  author={Lindemann, Lars and Cleaveland, Matthew and Shim, Gihyun and Pappas, George J},
  journal={IEEE Robotics and Automation Letters},
  volume={8},
  number={8},
  pages={5116--5123},
  year={2023},
  publisher={IEEE}
}

@article{zecchin2024forking,
  title={Forking uncertainties: Reliable prediction and model predictive control with sequence models via conformal risk control},
  author={Zecchin, Matteo and Park, Sangwoo and Simeone, Osvaldo},
  journal={IEEE Journal on Selected Areas in Information Theory},
  volume={5},
  pages={44--61},
  year={2024},
  publisher={IEEE}
}

@inproceedings{angelopoulos2024conformal,
  title={Conformal risk control},
  author={Angelopoulos, Anastasios and Bates, Stephen and Fisch, Adam and Lei, Lihua and Schuster, Tal},
  booktitle={International Conference on Learning Representations},
  volume={2024},
  pages={55198--55218},
  year={2024}
}

@article{fan2010sharp,
  title={Sharp bounds on the distribution of treatment effects and their statistical inference},
  author={Fan, Yanqin and Park, Sang Soo},
  journal={Econometric Theory},
  volume={26},
  number={3},
  pages={931--951},
  year={2010},
  publisher={Cambridge University Press}
}

@article{assran2025vjepa2,
  title={{V-JEPA 2}: Self-Supervised Video Models Enable Understanding, Prediction and Planning},
  author={Assran, Mido and Bardes, Adrien and Fan, David and Garrido, Quentin and Howes, Russell and Komeili, Mojtaba and Muckley, Matthew and Rizvi, Ammar and Roberts, Claire and Sinha, Koustuv and Zholus, Artem and Arnaud, Sergio and Gejji, Abha and Martin, Ada and Hogan, Francois Robert and Dugas, Daniel and Bojanowski, Piotr and Khalidov, Vasil and Labatut, Patrick and Massa, Francisco and Szafraniec, Marc and Krishnakumar, Kapil and Li, Yong and Ma, Xiaodong and Chandar, Sarath and Meier, Franziska and LeCun, Yann and Rabbat, Michael and Ballas, Nicolas},
  journal={arXiv preprint arXiv:2506.09985},
  year={2025},
}

@inproceedings{lekeufack2024conformal,
  title={Conformal decision theory: Safe autonomous decisions from imperfect predictions},
  author={Lekeufack, Jordan and Angelopoulos, Anastasios N and Bajcsy, Andrea and Jordan, Michael I and Malik, Jitendra},
  booktitle={2024 IEEE International Conference on Robotics and Automation (ICRA)},
  pages={11668--11675},
  year={2024},
  organization={IEEE}
}

@inproceedings{prinster2026conformal,
  title = 	 {Conformal Policy Control},
  author =       {Prinster, Drew and Fannjiang, Clara and Park, Ji Won and Cho, Kyunghyun and Liu, Anqi and Saria, Suchi and Stanton, Samuel Don},
  booktitle = 	 {Proceedings of the 43rd International Conference on Machine Learning},
  pages = 	 {99772--99824},
  year = 	 {2026},
  volume = 	 {306},
 }

@book{imbens2015causal, 
  place={Cambridge}, 
  title={Causal Inference for Statistics, Social, and Biomedical Sciences: An Introduction}, 
  publisher={Cambridge University Press},
  author={Imbens, Guido W. and Rubin, Donald B.}, 
  year={2015}
 }

@article{ramdas2025hypothesis,
  title={Hypothesis testing with e-values},
  author={Ramdas, Aaditya and Wang, Ruodu},
  journal={Foundations and Trends{\textregistered} in Statistics},
  volume={1},
  number={1-2},
  pages={1--390},
  year={2025},
  publisher={Emerald Publishing Limited}
}

@article{jin2026conformalpolicy,
  title={Conformal Policy Learning with Distribution-Free Safety Guarantees},
  author={Jin, Ying and Egami, Naoki},
  journal={arXiv preprint arXiv:2609.17296},
  year={2026}
}

@book{vovk2005algorithmic,
  title={Algorithmic learning in a random world},
  author={Vovk, Vladimir and Gammerman, Alexander and Shafer, Glenn},
  year={2005},
  publisher={Springer}
}

@inproceedings{swaminathan2015counterfactual,
  title={Counterfactual risk minimization: Learning from logged bandit feedback},
  author={Swaminathan, Adith and Joachims, Thorsten},
  booktitle={International Conference on Machine Learning},
  pages={814--823},
  year={2015},
  organization={PMLR}
}

@inproceedings{kallus2022harm,
  title={What's the harm? {S}harp bounds on the fraction negatively affected by treatment},
  author={Kallus, Nathan},
  booktitle={Advances in Neural Information Processing Systems},
  volume={35},
  pages={15996--16009},
  year={2022}
}

@inproceedings{gao2025bridging,
  title = 	 {Bridging Multiple Worlds: Multi-marginal Optimal Transport for Causal Partial-identification Problem},
  author =       {Gao, Zijun and Ge, Shu and Qian, Jian},
  booktitle = 	 {Proceedings of The 28th International Conference on Artificial Intelligence and Statistics},
  pages = 	 {721--729},
  year = 	 {2025},
  volume = 	 {258},
  series = 	 {Proceedings of Machine Learning Research},
  }

@article{bonferroni1936teoria,
  title={Teoria statistica delle classi e calcolo delle probabilit{\`a}},
  author={Bonferroni, Carlo},
  journal={Pubblicazioni del R. Istituto Superiore di Scienze Economiche e Commerciali di {F}irenze},
  volume={8},
  pages={3--62},
  year={1936}
}

@article{gibbs2025conformal,
  title={Conformal prediction with conditional guarantees},
  author={Gibbs, Isaac and Cherian, John J and Cand{\`e}s, Emmanuel J},
  journal={Journal of the Royal Statistical Society Series B: Statistical Methodology},
  volume={87},
  number={4},
  pages={1100--1126},
  year={2025},
  publisher={Oxford University Press, UK}
}

@InProceedings{zenati23a,
  title = 	 {Sequential Counterfactual Risk Minimization},
  author =       {Zenati, Houssam and Diemert, Eustache and Martin, Matthieu and Mairal, Julien and Gaillard, Pierre},
  booktitle = 	 {Proceedings of the 40th International Conference on Machine Learning},
  pages = 	 {40681--40706},
  year = 	 {2023},
  volume = 	 {202},
  series = 	 {Proceedings of Machine Learning Research},
}

@article{callaway2021bounds,
  title={Bounds on distributional treatment effect parameters using panel data with an application on job displacement},
  author={Callaway, Brantly},
  journal={Journal of Econometrics},
  volume={222},
  number={2},
  pages={861--881},
  year={2021},
  publisher={Elsevier}
}

\clearpage
\appendix
\onecolumn

\section{Related Work}
\label{app:related-work}

\subsection{Risk-averse decision-making and conformal policy learning}

The optimality of prediction sets as an interface between prediction and risk-averse decision-making was established by \citet{kiyani}, who showed that an optimal policy can be obtained by maximizing the worst-case utility over a suitably chosen prediction set for $Y$. This result was extended by \citet{zheng2026prediction} to action-dependent outcomes and factual utilities $u(a,Y(a))$, for which it suffices to guarantee coverage of the outcome associated with the selected action, a property termed \emph{policy-coupled coverage}.

For factual losses $\ell(a,\mathbf y)=\ell_a(y(a))$, all $Q\in\mathcal P_{\mathrm{obs}}$ yield the same violation probability, and hence \eqref{eq:dpo} recovers the formulation of \citet{zheng2026prediction}. For counterfactual losses, however, the violation probability generally depends on how the potential outcomes are coupled. Theorems~\ref{thm:equivalence_CPO} and~\ref{thm:core-evidence} establish that, even in this setting, restricting attention to prediction sets obtained by merging marginal e-values entails no loss of optimality, with coverage guaranteed uniformly over all compatible joint distributions.

Concurrent work by \citet{jin2026conformalpolicy} considers a setting closer to ours, in which the risk constraint also involves a counterfactual loss. Specifically, for binary treatments and outcomes, they maximize welfare subject to a bound on the probability of treatment-induced harm. Our formulation instead minimizes the expected loss certificate for general counterfactual losses and multiple actions. Despite this difference in objectives, the sharp upper bound underlying their safety constraint can be recovered as a special case of Proposition~\ref{prop:general-regret}.

To see this, let $0$ denote control and $1$ treatment, define $\mu_a(x)=\mathbb P\{Y(a)=1\mid X=x\}$, and set $Z_a=1-Y(a)$. Under treatment, positive regret is equivalent to treatment-induced harm, i.e., $Y(1)<Y(0)$. Taking $\nu=0$ and $h_{10}(v,u)=v-u$ in \eqref{eq:general-regret-tail} gives
\begin{align*}
 \rho_{1,x}(0)
 &=\min_{z\in\{0,1\}}\bigl(\mathbb P\{Z_1>z\mid X=x\}+\mathbb P\{Z_0<z\mid X=x\}\bigr)\\
 &=\min\{1-\mu_1(x),\mu_0(x)\}=:\gamma(x).
\end{align*}
This coincides with the sharp upper bound of \citet[Theorem~2]{kallus2022harm} used by \citet[Eq.~(3.8)]{jin2026conformalpolicy}. Moreover, the minimizing threshold $z^*(x)$ identifies the informative arm in their selective calibration procedure. Importantly, only the treatment arm contributes to the bound when $z^*(x)=0$, and only the control arm when $z^*(x)=1$.

For general pairwise counterfactual losses, however, several arms may contribute to the sharp bound in \eqref{eq:general-regret-tail} at a given context. While \citet{jin2026conformalpolicy} pool observations from the informative arms across contexts to compute a single conformal p-value, we calibrate each marginal score separately at level $\alpha\widehat w_a$ (Section~\ref{sec:regret-e-calibration}). Under suitable assumptions, \citet{jin2026conformalpolicy} further establish asymptotic welfare optimality and doubly robust asymptotic harm control with estimated weights. Our optimality results concern the oracle setting, while Proposition~\ref{prop:regret-calibrated-e-validity} provides finite-sample risk control for known logging propensities.

\subsection{Partial identification of counterfactual losses}

The treatment example in Figure~\ref{fig:toy_example} is closely related to the policy learning problem of \citet{ben2024policy}, who allow the costs of causing harm and forgoing a benefit to differ. Under such asymmetries, even the expected utility of a policy is generally unidentified. In our setting, the quantity of interest is the probability that a counterfactual loss exceeds a context-dependent certificate, which is also generally unidentified under bandit feedback. For two actions and absolute regret, this probability corresponds to a tail probability of the difference between two potential costs, for which sharp bounds follow from the classical results of \citet{makarov1982,fan2010sharp}. Proposition~\ref{prop:general-regret} extends this characterization to multiple actions and the class of pairwise counterfactual losses in \eqref{eq:pairwise-loss}, while retaining a one-dimensional optimization.

\citet{gao2025bridging} formulate partial identification with multiple potential outcomes as a multi-marginal optimal transport problem. In a similar spirit, we leverage multi-marginal optimal transport duality \citep{kellerer1984} to establish that the worst-case miscoverage probability of any prediction set admits an exact representation in terms of marginal expectations (Proposition~\ref{prop:core-conditional-certificate}). This representation underlies the optimality of marginal evidence merging established in Theorem~\ref{thm:core-evidence}.

\subsection{Conformal inference of counterfactual outcomes and e-values optimality }

\citet{leicandes} use weighted conformal prediction \citep{tibshirani} to construct prediction intervals for potential outcomes under covariate shift. One of their constructions combines two marginal intervals via a Bonferroni correction to cover the individual treatment effect. In our setting, both the shape of the marginal prediction sets and the allocation of the miscoverage budget are optimized for the downstream decision problem, as shown in Section~\ref{sec:known_marginals} for pairwise counterfactual losses.
\subsection{Optimality of e-merging functions.}
\citet{vovkwang2021} introduced e-merging functions for combining arbitrarily dependent e-values. \citet[Theorem~1]{wang2025} subsequently established that every e-merging function is pointwise dominated by a weighted arithmetic average of the input e-values and the constant one, and that such averages are admissible. While this result establishes optimality in the sense of pointwise dominance for given e-values, Theorem~\ref{thm:core-evidence} shows that jointly optimizing the marginal e-functions and their arithmetic merging weights attains the optimal expected loss certificate over all robustly valid joint prediction sets.

\section{Experimental Details and Additional Results}
\label{app:additional-experiments}

\subsection{Toy Example Figure \ref{fig:toy_example}}
\paragraph{Experimental Setting}
We consider binary treatment decisions $a\in\{0,1\}$ and ten equally likely patient contexts $x_j=(j+\tfrac12)/10$, $j=0,\ldots,9$. Larger outcomes indicate better health, with conditional potential-outcome distributions
\[
Y(a)\mid X=x \sim
\operatorname{Unif}\!\left[
\mu_a(x)-\frac{w(x)}{2},
\mu_a(x)+\frac{w(x)}{2}
\right],
\]
where $\mu_0(x)=0.5-0.1x$, $\mu_1(x)=0.5$, and $w(x)=0.15+0.2x$.
We compare the factual loss $\ell_{\mathrm{F}}(a,y)=1-y(a)$ with the asymmetric counterfactual loss
\[
\ell_{\mathrm{CF}}(a,y)
=(1-a)[y(1)-y(0)]_+
+6a[y(0)-y(1)]_+.
\]
Thus, treatment-induced harm receives six times the weight of missed treatment benefit.

For each loss, we minimize the average certificate over deterministic policies and nonnegative context-dependent certificates, subject to a marginal failure probability of at most $\alpha=0.1$. For counterfactual loss, this constraint must hold under every conditional coupling compatible with the specified outcome marginals. We evaluate the worst-case failure probability using the sharp two-marginal Makarov bound and solve the optimization by exact vertex enumeration. For comparison, we also compute a counterfactual-loss certificate for the factual-loss policy by fixing its actions and minimizing the average certificate under the same robust counterfactual-loss constraint. 

\subsection{LLM Routing}
\paragraph{LLM routing policy details}
The context $X\in\mathbb{R}^{70}$ combines a pretrained MiniLM embedding reduced to 64 principal components with six structural features: the logarithms of the word, character, and line counts (each incremented by one), the fractions of code and mathematical symbols, and the frequency of question marks. The projected embeddings are normalized to unit norm, while the structural features are standardized and scaled by $0.5$. All preprocessing parameters are estimated from the training split.

To simulate bandit feedback, we partition prompts into three groups according to the tertiles of the training prompt word counts. We associate each group, in increasing order of prompt length, with a model in increasing order of average monetary cost over the training split. Denoting the resulting assignment by $a_{\mathrm{len}}(x)$, the logging policy is given by
\[
  \pi_a(x)=\frac{0.5}{K}
  +0.5\,\mathbf{1}\{a=a_{\mathrm{len}}(x)\}.
\]
Thus, the logging policy combines length-based model selection with $50\%$ uniform exploration.
\paragraph{Estimating an upper bound on the worst-case violation probability}
For each method and test prompt $x_i$, fix the selected action $a_i$ and certificate $\nu_i$. Let $\widehat B_i(z)$ denote the right-hand side of \eqref{eq:union-bound} evaluated using the fitted conditional marginals at $(x_i,a_i,\nu_i)$. We choose $\widehat z_i$ at the midpoint of the leftmost interval minimizing $\widehat B_i$ over $[0,1]$. If $\nu_i=1/\epsilon$, we take $\widehat z_i=1$. When $\min_z\widehat B_i(z)\ge1$, we use $U_i=1$. Otherwise, we compute
\[
 U_i=\mathbf{1}\{Z_{i,a_i}>\widehat z_i\}+
 \sum_{a'\ne a_i}\mathbf{1}\{h_{a_i a'}(\widehat z_i,Z_{i,a'})>\nu_i\}.
\]
Conditional on the fitted procedure and $X_i=x_i$, the expectation of $U_i$ is either one or the right-hand side of \eqref{eq:union-bound} evaluated at $\widehat z_i$ under the true conditional marginals. Both are upper bounds on $\rho_{a_i,x_i}(\nu_i)$. We report the test average of $U_i$, retaining multiple violations on the same prompt. The test average is subject to sampling variability and is not an upper confidence bound.

\begin{figure}[h]
\centering
\includegraphics[width=0.45\textwidth]{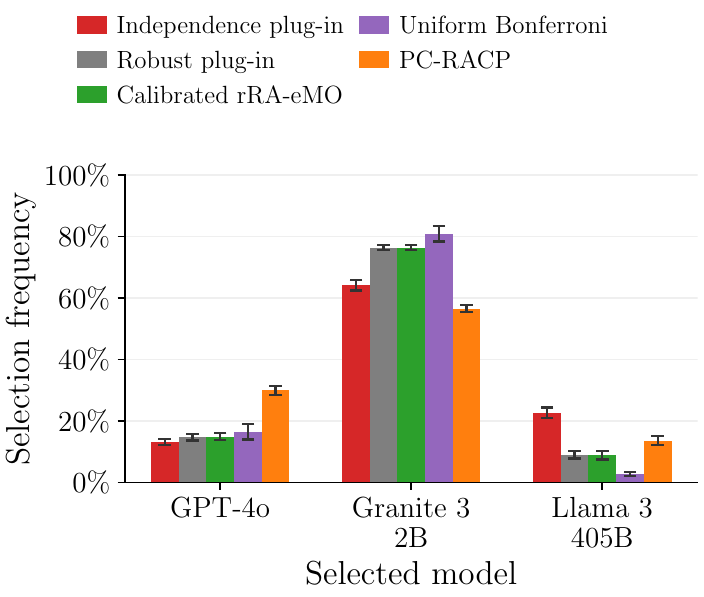}
\caption{Routing frequencies at $\alpha=0.05$ for the three-model SPROUT experiment. Each group shows the fraction of test prompts assigned to a candidate model by each method. Bars average ten matched repetitions, each with 2,000 test prompts; error bars are $\pm1.96$ repetition-level standard errors.}
\label{fig:llm-routing-frequencies}
\end{figure}

\paragraph{Routing frequencies}
Figure~\ref{fig:llm-routing-frequencies} reports the routing frequencies at $\alpha=0.05$. Calibrated rRA-eMO and the robust plug-in exhibit nearly identical routing frequencies, selecting Granite 3 2B, GPT-4o, and Llama 3 405B for approximately $76\%$, $15\%$, and $9\%$ of prompts, respectively. In contrast, PC-RACP selects GPT-4o twice as frequently ($30\%$), while Uniform Bonferroni routes $81\%$ of prompts to Granite 3 2B. The similarity between the routing frequencies of calibrated rRA-eMO and the robust plug-in is consistent with their comparable mean relative regret in Figure~\ref{fig:llm-routing}.

\FloatBarrier

\section{Proofs}
 We assume that $\mathcal X$ and $\mathcal Y$ are standard Borel spaces, including countable discrete spaces and Borel subsets of Euclidean spaces. All functions defining the optimization problems are Borel measurable, including the membership indicator $(x,\mathbf y)\mapsto\mathbf{1}\{\mathbf y\in C(x)\}$ of each prediction set $C$.
\subsection{Proof of Theorem \ref{thm:equivalence_CPO}}
\label{app:equivalence_CPO}
For any feasible prediction set $C$, consider the induced policy--certificate pair $(a_C,B_C)$ in \eqref{eq:regionaction}--\eqref{eq:regiondecision}. Under the standing measurability assumptions, the supremum in \eqref{eq:regiondecision} is universally measurable. Since $\mathcal A$ is finite and all compatible distributions share the same context marginal $P_X$, we may take $a_C$ and $B_C$ to be Borel measurable without loss of generality. By construction, almost surely under every compatible distribution,
\begin{equation}
  \{\ell(a_C(X),\mathbf{Y})>B_C(X)\} \subseteq \{\mathbf{Y}\notin C(X)\}.
\end{equation}
Hence, $(a_C,B_C)$ is feasible for \eqref{eq:dpo} and achieves the same objective value as $C$, implying $V_D(\alpha)\le V_C(\alpha)$.

Conversely, for any feasible pair $(a,\nu)$, the prediction set $C_{a,\nu}(x)=\{\mathbf{y}:\ell(a(x),\mathbf{y})\le\nu(x)\}$ satisfies, for every $Q\in\mathcal{P}_{\mathrm{obs}}$,
\begin{equation}
  Q\{\mathbf{Y}\notin C_{a,\nu}(X)\}=Q\{\ell(a(X),\mathbf{Y})>\nu(X)\}\le\alpha.
\end{equation}
Thus, $C_{a,\nu}$ is feasible for \eqref{eq:cpo}. Moreover, $B_{C_{a,\nu}}(x)\le\nu(x)$ by construction, including when $C_{a,\nu}(x)=\varnothing$ under our convention. Hence, $V_C(\alpha)\le V_D(\alpha)$, establishing equality. It follows that both constructions map optimal solutions to optimal solutions.

\subsection{Proof of Theorem \ref{thm:core-evidence}}
\label{app:core-evidence}

By Theorem~\ref{thm:equivalence_CPO}, $V_D(\alpha)=V_C(\alpha)$. Every admissible pair $(\mathbf e,\mathbf w)$ induces a feasible prediction set by \eqref{eq:e-merged-validity}, so $V_C(\alpha)\le V_E(\alpha)$.

For the reverse inequality, fix a feasible prediction set $C$ and apply Proposition~\ref{prop:core-conditional-certificate} to its miscoverage event $D=\{(x,\mathbf y):\mathbf y\notin C(x)\}$. This gives functions $f_a:\mathcal X\times\mathcal Y\to[0,1]$ satisfying
\begin{equation}
  \sum_a f_a(x,y(a))\ge\mathbf 1\{\mathbf y\notin C(x)\}
  \qquad\text{for every }(x,\mathbf y)\in\mathcal X\times\mathcal Y^K.
  \label{eq:e-proof-cover}
\end{equation}
We now use the functions $\{f_a\}_{a=1}^K$ to construct marginal e-functions $\mathbf{e}=(e_1,\ldots,e_K)$ and merging weights $\mathbf{w}=(w_1,\ldots,w_K)\in\Delta_K$ such that the resulting prediction region
\[
  C_{\mathbf{e},\mathbf{w}}(x)
  =\left\{\mathbf{y}\in\mathcal{Y}^K:
  G^{\mathrm{ext}}_{\mathbf{w}}\bigl((e_a(x,y(a)))_{a=1}^K\bigr)<1/\alpha\right\}
\]
is contained in $C(x)$ for every $x\in\mathcal X$. Denote the expected value of each function $f_a(\cdot)$ as
\[
  c_a:=\mathbb{E}[f_a(X,Y(a))].
\]
Because $C(x)$ is feasible, Proposition \ref{prop:core-conditional-certificate} gives
\[
  S:=\sum_a c_a=\sum_a\mathbb{E}[f_a(X,Y(a))]=\sup_{Q\in\mathcal{P}_{\mathrm{obs}}}Q\{\mathbf{Y}\notin C(X)\}\le\alpha.
\]
We denote functions with positive expectations, which we refer to as active, as $J=\{a:c_a>0\}$.

Suppose first that $J$ is non-empty and hence $S>0$. For every $a\in J$, define the e-function
\[
  e_a(x,v)=f_a(x,v)/c_a,
\]
and the corresponding weight
\[
  w_a=c_a/S.
\]
Then $e_a(X,Y(a))$ is a marginal e-function since its expectation is one, while weights satisfy $w_a>0$ and $\sum_{a\in J}w_a=1$. For inactive components $a\notin J$, set the weights to zero, $w_a=0$, and define the extended e-function
\begin{align}
  e_a(x,v)=
  \begin{cases}
  +\infty,&f_a(x,v)>0,\\
  0,&f_a(x,v)=0.
  \end{cases}
  \label{eq:extended_e_function}
\end{align}
Because $\mathbb{E}[f_a(X,Y(a))]=c_a=0$, we have $f_a(X,Y(a))=0$ and $e_a(X,Y(a))=0$ almost surely.

To the resulting collection of e-functions and weights, we apply the extended arithmetic merger $G^{\mathrm{ext}}_{\mathbf{w}}$ in \eqref{eq:extended-arithmetic-e-merger}. Note that its infinite branch can be activated under the event $\{\exists a: e_a=+\infty\}$, which under the data-generating marginals has probability zero. It follows that $G^{\mathrm{ext}}_{\mathbf{w}}$ corresponds to the ordinary weighted arithmetic average of the active e-values almost surely, and therefore has expectation
\[
  \sum_{a\in J}w_a\mathbb{E}[e_a(X,Y(a))]=\sum_{a\in J}w_a=1.
\]
Having established the validity of the marginal e-functions and their merger, we now show that $C_{\mathbf{e},\mathbf{w}}(x)\subseteq C(x)$ for every $x\in\mathcal X$.

Fix any $x$ and $\mathbf y\notin C(x)$. By \eqref{eq:e-proof-cover}, $\sum_a f_a(x,y(a))\ge1$. If $f_a(x,y(a))>0$ for some inactive coordinate $a\notin J$, then $e_a(x,y(a))=+\infty$ and
\[
  G^{\mathrm{ext}}_{\mathbf{w}}(e_1(x,y(1)),\ldots,e_K(x,y(K)))=+\infty \implies \mathbf{y}\notin C_{\mathbf{e},G^{\mathrm{ext}}_{\mathbf{w}}}(x)
\]
Otherwise, $e_a(x,y(a))=0$ for every $a\notin J$, and
\[
  G^{\mathrm{ext}}_{\mathbf{w}}(e_1(x,y(1)),\ldots,e_K(x,y(K))) =\frac{\sum_{a\in J}f_a(x,y(a))}{S} \ge\frac1S\ge\frac1\alpha \implies \mathbf{y}\notin C_{\mathbf{e},G^{\mathrm{ext}}_{\mathbf{w}}}(x)
\]
In both cases, for every $x$,
\[
  C_{\mathbf{e},G^{\mathrm{ext}}_{\mathbf{w}}}(x)\subseteq C(x).
\]
Since the function $B_C(x)$ is monotone under set inclusion it follows
\[
  C_{\mathbf{e},G^{\mathrm{ext}}_{\mathbf{w}}}(x)\subseteq C(x)\implies \mathbb{E}[B_{C_{\mathbf{e},G^{\mathrm{ext}}_{\mathbf{w}}}}(X)]\le\mathbb{E}[B_C(X)].
\]

If $S=0$, every $c_a$ vanishes. Use \eqref{eq:extended_e_function} for all coordinates with any $\mathbf w\in\Delta_K$. The merged variable vanishes almost surely under every compatible law. For every $\mathbf y\notin C(x)$, at least one $f_a(x,y(a))$ is positive by \eqref{eq:e-proof-cover}, so the merger is infinite. Thus the same inclusion and objective inequality hold.

From every feasible $C(x)$, we have constructed an extended arithmetic e-merged region with objective no larger than that of $C(x)$. Taking the infimum over feasible $C$ gives
\[
  V_E(\alpha)\le V_C(\alpha).
\]

Combining the two inequalities proves $V_E(\alpha)=V_C(\alpha)$, and Theorem~\ref{thm:equivalence_CPO} then gives $V_D(\alpha)=V_C(\alpha)=V_E(\alpha)$. If $C$ is optimal, the constructed pair must attain this common value. Conversely, an optimal pair induces a feasible region with the same objective and hence an optimal region.

\subsection{Proof of Proposition \ref{prop:general-regret}}
\label{app:general-regret}
We prove the result in three steps. First, we derive an upper bound on the worst-case failure probability $\rho_a(\nu)$, defined in \eqref{eq:worst-case-reg-fail}. Second, for finite cost supports, we construct a network from the marginal distributions and show that its maximum flow equals $\rho_a(\nu)$. Third, we use the max-flow/min-cut theorem to show that this maximum flow equals the upper bound, establishing sharpness. We then extend the result to compact cost supports by quantization.

In the following we consider a fixed $x$, $a$, and $\nu$, and drop $x$ from the notation. In particular, $T_{aa'}(z,\nu)$ abbreviates $T_{aa'}(z,\nu\mid x)$. Since the loss depends on the outcomes only through their costs, we consider couplings $\Pi$ of the cost variables. Write $\mathbf{Z}=(Z_1,\ldots,Z_K)$ and
\[
  \lambda_a(\mathbf{z})=\max\left\{0,\max_{a'\ne a}h_{aa'}(z_a,z_{a'})\right\}.
\]
Thus $\ell(a,\mathbf{Y})=\lambda_a(\mathbf{Z})$. Since $\nu\ge0$, failure occurs if and only if at least one comparison exceeds $\nu$.

\paragraph{Failure probability upper bound}  We first provide an upper bound on the worst-case probability of failure $\rho_a(\nu)$ as defined in \eqref{eq:worst-case-reg-fail}.

For any threshold $z\in \mathcal{Z}_a$, define
\[
  R_z=\left\{Z_a\le z,\quad h_{aa'}(z,Z_{a'})\le\nu \text{ for every }a'\ne a\right\}.
\]
Monotonicity in the selected cost gives $h_{aa'}(Z_a,Z_{a'})\le h_{aa'}(z,Z_{a'})$ on $R_z$. Hence $\lambda_a(\mathbf{Z})\le\nu$ throughout this region. By the union bound, every coupling $\pi\in\Pi$ satisfies
\begin{align}
  \pi(R_z) &\ge 1-\pi\{Z_a>z\} -\sum_{a'\ne a}\pi\{h_{aa'}(z,Z_{a'})>\nu\}\\
  &=F_a(z)-\sum_{a'\ne a}T_{aa'}(z,\nu).
\end{align}
It follows that
\begin{equation}
  \rho_a(\nu)\le 1-\max_{z\in \mathcal{Z}_a}\left[F_a(z)-\sum_{a'\ne a}T_{aa'}(z,\nu)\right]_+.
  \label{eq:regret-safe-upper-bound}
\end{equation}
The maximum is attained: $F_a$ is upper semicontinuous, while continuity of $h_{aa'}$ and Fatou's lemma imply that $z\mapsto T_{aa'}(z,\nu)$ is lower semicontinuous. The maximized function is therefore upper semicontinuous on the compact interval $\mathcal{Z}_a$.

\paragraph{Network construction} We now prove that this upper bound is sharp, applying the max-flow/min-cut theorem on a network constructed from the marginal cost distributions. We first consider cost distributions with finite support and write $p_{a'}(u)=\pi\{Z_{a'}=u\}$, which is the same for every coupling $\pi\in\Pi$.

\begin{figure}[htbp]
\centering
\begin{tikzpicture}[
  >=Stealth, font=\small,
  vertex/.style={circle,draw,minimum size=8mm,inner sep=1pt},
  sourcepart/.style={vertex,fill=blue!12,draw=blue!65!black},
  sinkpart/.style={vertex,fill=gray!12,draw=gray!70!black},
  edge/.style={->,draw=gray!65!black},
  cutedge/.style={->,draw=red!75!black,line width=1.2pt,dashed},
  capacitylabel/.style={font=\scriptsize,fill=white,inner sep=1.5pt}
]
\node[sourcepart] (s) at (0,0) {$s$};
\node[sourcepart] (v0) at (2,1.8) {$0$};
\node[sourcepart] (v2) at (2,0) {$2$};
\node[sinkpart] (v4) at (2,-1.8) {$4$};
\node[sourcepart] (r0) at (5.5,2) {$(2,0)$};
\node[sinkpart] (r1) at (5.5,-0.65) {$(3,1)$};
\node[sinkpart] (r2) at (5.5,0.65) {$(2,2)$};
\node[sinkpart] (r3) at (5.5,-2) {$(3,3)$};
\node[sinkpart] (t) at (8,0) {$t$};

\draw[edge] (s) -- node[capacitylabel,above left] {$p_a(0)$} (v0);
\draw[edge] (s) -- node[capacitylabel,above] {$p_a(2)$} (v2);
\draw[cutedge] (s) -- node[capacitylabel,below left] {$p_a(4)$} (v4);
\draw[edge] (v2) -- node[capacitylabel,pos=0.43,above,sloped] {$f_{2,2,0}$} (r0);
\draw[edge] (v4) -- node[capacitylabel,pos=0.64,above,sloped] {$f_{4,2,0}$} (r0);
\draw[edge] (v4) -- node[capacitylabel,pos=0.55,below,sloped] {$f_{4,3,1}$} (r1);
\draw[edge] (v4) -- node[capacitylabel,pos=0.57,above,sloped] {$f_{4,2,2}$} (r2);
\draw[cutedge] (r0) -- node[capacitylabel,above right] {$p_2(0)$} (t);
\draw[edge] (r1) -- node[capacitylabel,below] {$p_3(1)$} (t);
\draw[edge] (r2) -- node[capacitylabel,above] {$p_2(2)$} (t);
\draw[edge] (r3) -- node[capacitylabel,below right] {$p_3(3)$} (t);

\node[align=center] at (2,2.8) {Chosen cost $v$};
\node[align=center] at (5.5,2.8) {Competitor-cost $(a',u)$};
\node[rectangle,draw=blue!65!black,fill=blue!12,minimum size=3mm] at (0.2,-3.2) {};
\node[anchor=west,font=\scriptsize] at (0.45,-3.2) {Source side};
\node[rectangle,draw=gray!70!black,fill=gray!12,minimum size=3mm] at (3,-3.2) {};
\node[anchor=west,font=\scriptsize] at (3.25,-3.2) {Sink side};
\draw[cutedge] (5.5,-3.2) -- (6.1,-3.2);
\node[anchor=west,font=\scriptsize] at (6.2,-3.2) {Cut edges};
\end{tikzpicture}
\caption{Illustration of the flow network and a candidate threshold cut for regret, with $h_{aa'}(v,u)=v-u$. In this case $a=1$ and the certificate is $\nu=1$. The cost $v$ of the chosen action has support $\{0,2,4\}$, while the cost $u$ of competitor $a'=2$ has support $\{0,2\}$, and the cost $u$ of competitor $a'=3$ has support $\{1,3\}$. Edges $f_{v,a',u}$ between the selected action and competitors $a'$ exist if the difference in costs $v-u$ exceeds $\nu$. The minimum cut is in red with blue nodes assigned to the source side and grey ones to the sink.}
\label{fig:regret-flow-cut}
\end{figure}
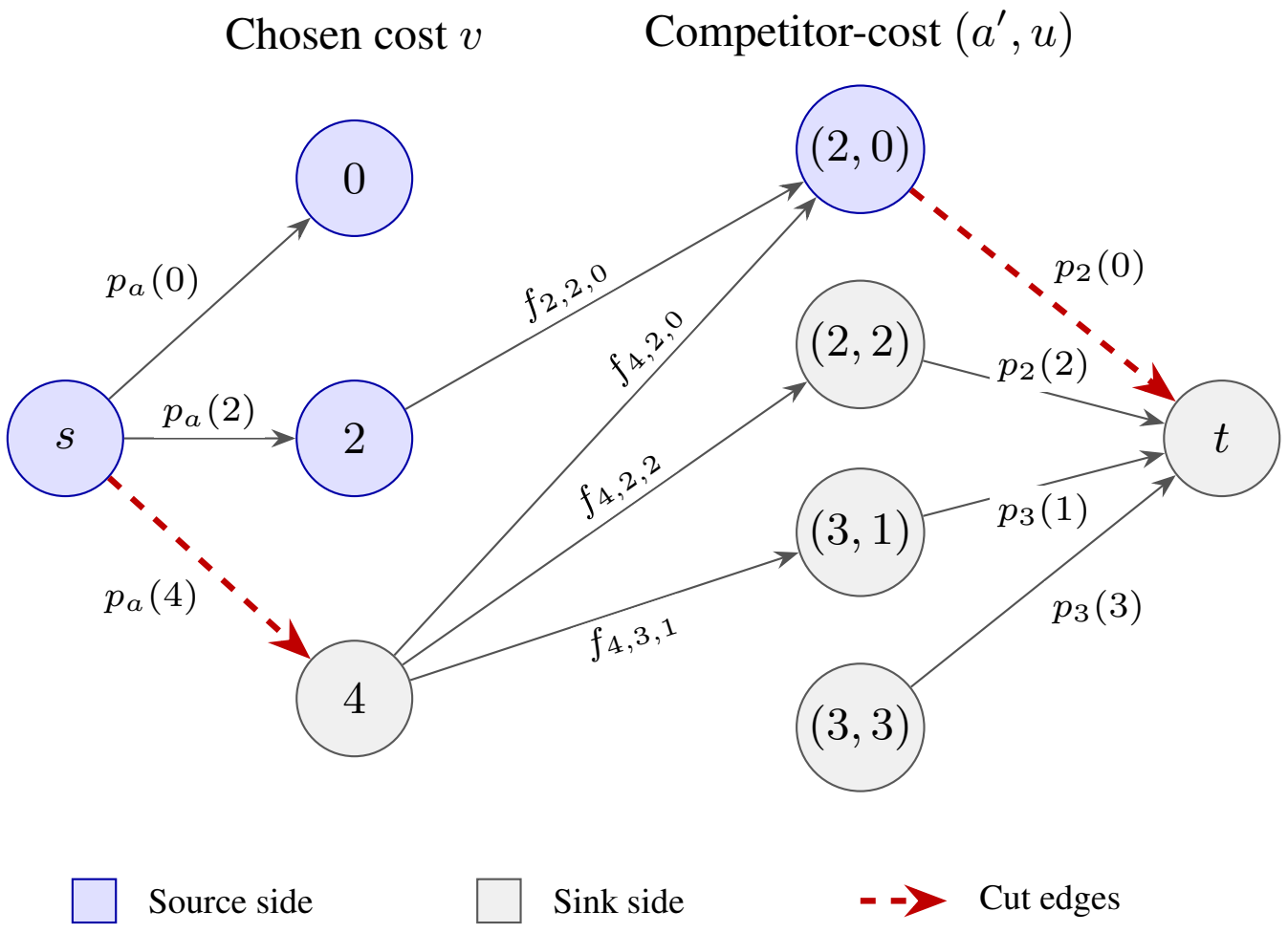

The flow network is illustrated in Figure~\ref{fig:regret-flow-cut} and constructed as follows. It has a source $s$, a sink $t$, left vertices corresponding to the possible values $v$ of the selected action's cost $Z_a$, and right vertices corresponding to pairs $(a',u)$, where $a'\ne a$ identifies a competitor and $u$ is a possible value of its cost $Z_{a'}$. The source is connected to every left vertex, and every right vertex is connected to the sink. Each edge $s\to v$ has capacity $p_a(v)$, and each edge $(a',u)\to t$ has capacity $p_{a'}(u)$. We include a directed edge $v\to(a',u)$ whenever $h_{aa'}(v,u)>\nu$, with capacity $2$. Since the total capacity leaving the source is $1$, this middle-edge capacity never restricts a feasible flow. Note that the flows $f_{v,a',u}$ on edges $v\to(a',u)$ must satisfy the capacity constraints imposed by the marginal distributions, i.e.
\begin{equation}
  \sum_{a'\ne a}\sum_u f_{v,a',u}\le p_a(v), \qquad \sum_v f_{v,a',u}\le p_{a'}(u).
  \label{eq:norm_condition}
\end{equation}

\paragraph{Flow-failure probability equivalence} We now show that the maximum flow in the constructed network equals the largest possible failure probability obtained maximizing over all couplings $\Pi$ with given marginal distributions.

\emph{(Coupling $\to$ flow)} We first show that any fixed coupling $\pi\in\Pi$ induces feasible flows $\{f_{v,a',u}\}$ whose sum equals the failure probability under $\pi$.

For each cost vector $(Z_1,\ldots,Z_K)$ satisfying the failure condition $\lambda_a(\mathbf{Z})>\nu$, denote by $J$ the smallest index $a'\ne a$ such that $h_{aa'}(Z_a,Z_{a'})>\nu$. For the remaining, non-failing, cost vectors set $J=a$. Define the flows on edges $v\to(a',u)$ as
\[
  f_{v,a',u} =\pi\{Z_a=v,\ Z_{a'}=u,\ J=a'\}, \qquad a'\ne a.
\]
Only edges with $h_{aa'}(v,u)>\nu$ receive positive flow. The capacity constraints follow from
\[
  \sum_{a'\ne a}\sum_u f_{v,a',u}=\pi\{Z_a=v,J\ne a\}\le p_a(v), \qquad \sum_v f_{v,a',u} =\pi\{Z_{a'}=u,J=a'\}\le p_{a'}(u).
\]
Thus the flow is feasible. Because $J$ selects exactly one competitor on each failing cost vector $(Z_1,\ldots,Z_K)$, the events defining the edge flows partition the failure event, and
\[
  \sum_{a'\ne a}\sum_{v,u} f_{v,a',u} =\pi\{J\ne a\} =\pi\{\lambda_a(\mathbf{Z})>\nu\}.
\]
Hence the maximum flow value is at least the failure probability under every coupling $\pi$.

\emph{(Flow $\to$ coupling)} We now show that feasible flows $\{f_{v,a',u}\}$ can be used to construct a coupling $\pi\in\Pi$ whose failure probability is at least the flow value.

Take feasible flows $\{f_{v,a',u}\}$ satisfying \eqref{eq:norm_condition} and denote the total flow by
\[
  M=\sum_{a'\ne a}\sum_{v,u}f_{v,a',u}\le 1.
\]
For the action $a$, define the unused marginal mass at each value $v$ as
\[
  r_a(v)=p_a(v)-\sum_{a'\ne a}\sum_u f_{v,a',u}\ge 0.
\]
For each comparator $a'$, denote the incoming flow as
\[
  m_{a'}=\sum_{v,u}f_{v,a',u},
\]
and the unused marginal mass at value $u$ as
\[
  r_{a'}(u)=p_{a'}(u)-\sum_v f_{v,a',u}\ge 0.
\]
The residual masses satisfy
\[
  \sum_v r_a(v)=1-M, \qquad \sum_u r_{a'}(u)=1-m_{a'}.
\]
For each comparator $a'$, define the remaining-cost distribution as
\[
  q_{a'}(u)=\frac{r_{a'}(u)}{1-m_{a'}} \quad\text{when }m_{a'}<1.
\]
Thus $q_{a'}$ is a probability mass function when $m_{a'}<1$. If $m_{a'}=1$, choose any probability mass function $q_{a'}$ on the support of $Z_{a'}$.

Setting $f_{v,a',u}=0$ on pairs without an edge, we define a joint probability distribution $\pi$, such that for any vector $\mathbf{z}=(z_1,\ldots,z_K)$
\[
  \pi(\mathbf{z}) = r_a(z_a)\prod_{k\ne a}q_k(z_k) + \sum_{a'\ne a} f_{z_a,a',z_{a'}} \prod_{k\notin\{a,a'\}}q_k(z_k).
\]
All terms are nonnegative. Since each $\sum_z q_k(z)=1$, summing over all cost vectors gives
\[
  \sum_{\mathbf{z}}\pi(\mathbf{z}) =\sum_v r_a(v)+\sum_{a'\ne a}\sum_{v,u}f_{v,a',u} =(1-M)+M=1.
\]
Moreover, the distribution is a valid coupling, i.e $\pi\in\Pi$, since it has the correct marginals
\[
  \pi(Z_a=v) =r_a(v)+\sum_{a'\ne a}\sum_u f_{v,a',u} =p_a(v).
\]
and
\[
  \pi(Z_{a'}=u) =\sum_v f_{v,a',u}+(1-m_{a'})q_{a'}(u) =p_{a'}(u).
\]
Expressing the failure probability under $\pi$ we obtain
\begin{align}
  \pi\{\lambda_a(\mathbf{Z})>\nu\} &=\sum_{\mathbf{z}}\mathbf{1}\{\lambda_a(\mathbf{z})>\nu\}\pi(\mathbf{z})\\
  &\ge\sum_{\mathbf{z}}\mathbf{1}\{\lambda_a(\mathbf{z})>\nu\} \sum_{a'\ne a} f_{z_a,a',z_{a'}} \prod_{k\notin\{a,a'\}}q_k(z_k)\\
  &=\sum_{a'\ne a}\sum_{v,u}f_{v,a',u} =M,
\end{align}
where the first inequality follows from dropping the nonnegative contribution $r_a(z_a)\prod_{k\ne a}q_k(z_k)$, the second equality follows from the fact that $f_{v,a',u}>0$ implies $\lambda_a(\mathbf{z})\ge h_{aa'}(v,u)>\nu$, and the fact that each $q_k$ is a probability mass function. Applying this construction to a maximum flow shows that the largest possible failure probability is at least the maximum flow value. Together with the opposite inequality established above, this proves equality.

\paragraph{Maximum flow computation} In light of the established equivalence between the worst-case failure probability and the maximum flow, we now evaluate the maximum flow by leveraging the max-flow/min-cut theorem. The minimum cut has capacity that is at most $1$ since a valid cut can be obtained cutting all edges leaving the source $s$ giving a cut of capacity $1$. Hence no middle edge $v\to(a',u)$, of capacity $2$, crosses a minimum cut. For a minimum cut, let $S$ be the set of left vertices on the source side, and let $N(S)$ be their right neighbors. Every vertex in $N(S)$ must also lie on the source side. Otherwise, a middle edge would cross the cut, giving it capacity at least $2$, although a cut of capacity $1$ exists. It follows that the cheapest cut for a given $S$ has capacity
\[
  \sum_{v\notin S}p_a(v)+\sum_{(a',u)\in N(S)}p_{a'}(u).
\]
The neighborhoods of vertices associated to action $a$ are nested. In fact, if $v_1\le v_2$, then $h_{aa'}(v_1,u)>\nu$ implies $h_{aa'}(v_2,u)>\nu$ for every competitor $a'$. Thus $N(v_1)\subseteq N(v_2)$. For nonempty $S$, let $z=\max S$. Adding every left vertex $v\le z$ to $S$ introduces no new right neighbors and can only reduce the cut capacity. A minimum cut can therefore be chosen either with $S=\varnothing$, giving capacity $1$, or with $S=\{v:v\le z\}$, giving capacity
\[
  \mathbb{P}\{Z_a>z\}+\sum_{a'\ne a}\mathbb{P}\{h_{aa'}(z,Z_{a'})>\nu\} =1-F_a(z)+\sum_{a'\ne a}T_{aa'}(z,\nu).
\]
The max-flow/min-cut theorem gives
\[
  \rho_a(\nu)=1-\max_{z\in \mathcal{Z}_a} \left[F_a(z)-\sum_{a'\ne a}T_{aa'}(z,\nu)\right]_+.
\]
For finite supports, searching over $\mathcal{Z}_a$ is equivalent to searching over the support of $Z_a$: between successive support points $F_a$ is constant and each $T_{aa'}$ is nondecreasing. This proves the finite-support result.

\paragraph{Extension to compact supports} For each cost interval, define the quantization operator
\[
  \mathsf{Q}_{a',\delta}(u)=\underline z_{a'}+ \delta\left\lfloor\frac{u-\underline z_{a'}}{\delta}\right\rfloor.
\]
It takes finitely many values in $\mathcal{Z}_{a'}$ and changes each cost by at most $\delta$. Uniform continuity of the finitely many comparison functions gives $\omega(\delta)\downarrow0$ such that changing both inputs by at most $\delta$ changes every comparison, and hence the loss, by at most $\omega(\delta)$.

Let $\rho_{a,\delta}$ be the worst-case failure probability for the quantized marginals. Every coupling of the quantized variables can be lifted to the original marginals by drawing each original cost conditional on its quantized value. Therefore,
\[
  \rho_{a,\delta}(\nu+\omega(\delta))\le\rho_a(\nu).
\]
By the finite-support result, choose a minimizing threshold $z_\delta$ in the support of $\mathsf{Q}_{a,\delta}(Z_a)$. Since $\mathbb{P}\{\mathsf{Q}_{a,\delta}(Z_a)\le z_\delta\}\le F_a(z_\delta+\delta)$, we obtain
\begin{align}
  \rho_a(\nu)\ge\min\biggl\{1,\ &1-F_a(z_\delta+\delta)\notag\\
  &+\sum_{a'\ne a}\mathbb{P}\bigl\{ h_{aa'}(z_\delta,\mathsf{Q}_{a',\delta}(Z_{a'}))> \nu+\omega(\delta)\bigr\}\biggr\}.
  \label{eq:pairwise-quantized-bound}
\end{align}
Along a sequence $\delta\downarrow0$, compactness gives a subsequence with $z_\delta\to z\in \mathcal{Z}_a$. For each competitor, continuity implies
\[
  \mathbf{1}\{h_{aa'}(z,Z_{a'})>\nu\} \le\liminf_{\delta\downarrow0} \mathbf{1}\{h_{aa'}(z_\delta,\mathsf{Q}_{a',\delta}(Z_{a'}))> \nu+\omega(\delta)\}.
\]
Fatou's lemma and upper semicontinuity of $F_a$ now show that the lower limit of the right-hand side of \eqref{eq:pairwise-quantized-bound} is at least
\[
  \min\left\{1,1-F_a(z)+\sum_{a'\ne a}T_{aa'}(z,\nu)\right\}.
\]
This quantity is at least the minimum over all thresholds. Together with \eqref{eq:regret-safe-upper-bound}, this proves \eqref{eq:general-regret-tail} for compact supports. The proof uses monotonicity only in the selected cost; monotonicity in the competitor cost is also useful for computing the induced decisions.

\section{Oracle construction for pairwise counterfactual losses}
\label{app:regret-oracle-construction}
This appendix gives the failure-tolerance allocation and scalar optimization used in Section~\ref{sec:known_marginals}, followed by the prediction-region and e-merging details.The allocation follows the approach of \citep[Section~3]{kiyani}.

\subsection{Failure-tolerance allocation and oracle policy}
The worst-case failure probability $\rho_{a,x}(\nu)$ can be used to characterize the smallest certificate $\nu$ that is compatible with a prescribed conditional failure tolerance level $t\in[0,1]$ as
\begin{equation}
  \theta_\ell(x,t) = \min_{a\in\mathcal{A}} \min\left\{ \nu\in[0,L]: \rho_{a,x}(\nu)\le t \right\}.
  \label{eq:regret-frontier}
\end{equation}
Based on $\theta_\ell(x,t)$, the  rRA-DPO problem amounts to an allocation of conditional failure tolerances $t(x)$ across contexts
\begin{equation}
  \begin{aligned}
  V_D(\alpha) = \min_{t:\mathcal{X}\to[0,1]} \quad &\mathbb{E}[\theta_\ell(X,t(X))]\\
  \text{s.t.}\quad &\mathbb{E}[t(X)]\le\alpha.
  \end{aligned}
  \label{eq:regret-coverage-allocation}
\end{equation}
To see why the failure budget can be allocated across contexts, fix a policy--certificate pair $(a,\nu)$ and let $D=\{(x,\mathbf y):\ell(a(x),\mathbf y)>\nu(x)\}$. Its worst-case failure probability is the average of the worst-case conditional failure probabilities $t(x)=\rho_{a(x),x}(\nu(x))$, i.e.,
\begin{equation}
  \sup_{Q\in\mathcal P_{\mathrm{obs}}}Q(D)=\mathbb E_{P_X}[t(X)].
  \label{eq:conditional-risk-identity}
\end{equation}
By Proposition~\ref{prop:general-regret}, $t$ is obtained by optimizing a Borel function over a scalar threshold. The measurable projection theorem therefore allows us to take a Borel version of $t$ under $P_X$. For any compatible $Q$, conditioning on $X$ gives $Q(D)\le\mathbb E[t(X)]$. For the reverse inequality, integrate \eqref{eq:core-evidence-pointwise} over any coupling in $\Pi_x$ and take the supremum to obtain
\[
 t(x)\le \sum_{j=1}^K\mathbb E[f_j(X,Y(j))\mid X=x]
\]
for $P_X$-almost every $x$. Taking expectations and applying \eqref{eq:core-evidence-bridge} gives $\mathbb E[t(X)]\le\sup_{Q\in\mathcal P_{\mathrm{obs}}}Q(D)$.

Hence, $(a,\nu)$ is robustly feasible if and only if $\mathbb E[t(X)]\le\alpha$. Moreover, by the definition of $\theta_\ell$, this pair satisfies $\nu(x)\ge\theta_\ell(x,t(x))$. Conversely, for any measurable allocation $t$ satisfying $\mathbb{E}[t(X)]\le\alpha$, choose a measurable action--certificate pair attaining $\theta_\ell(x,t(x))$. Its conditional failure probability is at most $t(x)$, so it is robustly feasible and has objective $\mathbb{E}[\theta_\ell(X,t(X))]$.

The allocation problem has the same scalar Lagrangian structure as \citep[Section~3, Theorem~3.2]{kiyani}, with conditional failure probabilities in place of coverage probabilities and a robust loss frontier in place of a utility frontier. The following statement retains measurable selections and complementary slackness for this setting.

\begin{proposition}[Scalar characterization of the oracle]
\label{prop:regret-scalar}
Assuming that $P_X$ is nonatomic, there exist $\beta^*\ge0$ and a measurable selection
\begin{equation}
  t^*(x)\in g(x,\beta^*),\qquad g(x,\beta)=\argmin_{t\in[0,1]} \{\theta_\ell(x,t)+\beta t\},
  \label{eq:regret-scalar-rule}
\end{equation}
such that $\mathbb{E}[t^*(X)]\le\alpha$ and $\beta^*(\mathbb{E}[t^*(X)]-\alpha)=0$. This selection solves \eqref{eq:regret-coverage-allocation}.
\end{proposition}
\begin{proof}
See Appendix \ref{app:regret-scalar}
\end{proof}

Let $t^*(\cdot)$ be the solution to \eqref{eq:regret-coverage-allocation}. The optimal policy--certificate pair $(a^*,\nu^*)$ for the rRA-DPO problem is given by
\begin{align}
  a^*(x)&\in\argmin_{a\in\mathcal{A}}\min\left\{\nu\in[0,L]:\rho_{a,x}(\nu)\le t^*(x)\right\},\\
  \nu^*(x)&=\theta_\ell(x,t^*(x)).
\end{align}

\subsection{Proof of Proposition \ref{prop:regret-scalar}}
\label{app:regret-scalar}
For each context $x$, consider the available failure-tolerance--certificate pairs
\[
  \Gamma(x)=\left\{(t,b)\in[0,1]\times[0,L]: \theta_\ell(x,t)\le b\right\}.
\]
Here $t$ is the allowed conditional failure probability, and $b$ is a certificate at least as large as the smallest certificate available at that tolerance. For measurable functions $t(\cdot),b(\cdot)$, define the set of attainable average pairs
\[
  \mathcal{S}= \left\{ (\mathbb{E}[t(X)],\mathbb{E}[b(X)]): (t(x),b(x))\in\Gamma(x) \quad P_X\text{-a.e.} \right\}.
\]
Thus $(r,v)\in\mathcal{S}$ records an average failure tolerance $r$ and an average certificate $v$.

The definition of $\Gamma(x)$ permits certificates $b$ larger than $\theta_\ell(x,t)$. However, for any fixed tolerance allocation $t(\cdot)$, minimizing $\mathbb{E}[b(X)]$ selects $b(x)=\theta_\ell(x,t(x))$. Thus the reformulation has the same optimal value as the original problem. Thus problem \eqref{eq:regret-coverage-allocation} is equivalent to
\[
  \min\{v:(r,v)\in\mathcal{S},\ r\le\alpha\}.
\]
Define the feasible set
\[
  \mathcal{S}_\alpha=\{(r,v)\in\mathcal{S}:r\le\alpha\}.
\]
This set is nonempty because $(0,L)\in\mathcal{S}_\alpha$. To establish existence of an optimal pair, we show that $\mathcal{S}$ is compact. Since $r\le\alpha$ is a closed constraint, $\mathcal{S}_\alpha$ is then compact as well.

To prove closedness of $\mathcal{S}$ we first show that $\Gamma(x)$ is closed. Note that for each action $a$, the function $b\mapsto\rho_{a,x}(b)$ is lower semicontinuous. Indeed, for a fixed coupling $\pi$ and $b_n\to b$,
\[
  \mathbf{1}\{\ell(a,\mathbf{Y})>b\} \le\liminf_n\mathbf{1}\{\ell(a,\mathbf{Y})>b_n\}.
\]
Since the indicator function is nonnegative, Fatou's lemma gives for any coupling $\pi$,
\[
  \pi\{\ell(a,\mathbf{Y})>b\} \le\liminf_n\pi\{\ell(a,\mathbf{Y})>b_n\},
\]
which holds when taking supremum over couplings.

Consequently, for every $t\in[0,1]$, the set
\[
  \{b\in[0,L]:\rho_{a,x}(b)\le t\}
\]
is compact and nonempty, since it contains $L$. Since there are finitely many actions, the minimum defining $\theta_\ell(x,t)$ is attained. Thus
\[
  \Gamma(x)=\bigcup_{a\in\mathcal{A}} \left\{(t,b)\in[0,1]\times[0,L]: \rho_{a,x}(b)\le t\right\}.
\]
Each set in this finite union is closed by lower semicontinuity. Hence $\Gamma(x)$ is closed and bounded, and therefore compact.

The set $\mathcal{S}$ is the Aumann integral of $\Gamma$, i.e., the set of all average pairs obtained by measurably choosing an allowed pair $(t(x),b(x))\in\Gamma(x)$ at each context $x$ and averaging over $P_X$. Since $\Gamma$ is measurable, has nonempty compact values, and is uniformly bounded by $[0,1]\times[0,L]$, the Aumann integral theorem \citep{aumann1965} implies that $\mathcal{S}$ is compact. Because $P_X$ is nonatomic, the same theorem also implies that $\mathcal{S}$ is convex.

The feasible set $\mathcal{S}_\alpha=\{(r,v)\in\mathcal{S}:r\le\alpha\}$ is nonempty and compact, so the objective $v$ attains its minimum at some $(r^*,v^*)$. Moreover, $(0,L)$ is strictly feasible because $0<\alpha$.

By convexity and strict feasibility, there exists $\beta^*\ge0$ such that
\[
  \beta^*(r^*-\alpha)=0, \qquad v^*+\beta^*r^* \le v+\beta^*r \quad\text{for every }(r,v)\in\mathcal{S}.
\]
Choose measurable functions $(t^*,b^*)$ attaining the optimal pair $(r^*,v^*)$. It follows that they minimize
\[
  \mathbb{E}[b(X)+\beta^*t(X)]
\]
over measurable selections of $\Gamma$.

By the measurable minimum theorem, this minimization can be performed pointwise. Since the smallest admissible $b$ at tolerance $t$ is $\theta_\ell(x,t)$, we obtain
\[
  b^*(x)=\theta_\ell(x,t^*(x)), \qquad t^*(x)\in \argmin_{t\in[0,1]} \{\theta_\ell(x,t)+\beta^*t\}
\]
for $P_X$-almost every $x$.

The selected functions satisfy $\mathbb{E}[t^*(X)]=r^*\le\alpha$ and complementary slackness. Finally, for any feasible allocation $t$,
\[
  \begin{aligned}
  \mathbb{E}[\theta_\ell(X,t^*(X))] +\beta^*\mathbb{E}[t^*(X)] &\le \mathbb{E}[\theta_\ell(X,t(X))] +\beta^*\mathbb{E}[t(X)]\\
  &\le \mathbb{E}[\theta_\ell(X,t(X))] +\beta^*\alpha\\
  &= \mathbb{E}[\theta_\ell(X,t(X))] +\beta^*\mathbb{E}[t^*(X)].
  \end{aligned}
\]
Canceling the common penalty shows that $t^*$ solves \eqref{eq:regret-coverage-allocation}, completing the proof.

\subsection{Optimal prediction region and marginal e-functions}
\label{app:regret-oracle-e-details}
Use the oracle pair $(a^*,\nu^*)$ above and the notation $r^*(x)=\rho_{a^*(x),x}(\nu^*(x))$. For $r^*(x)<1$, use the indicators in \eqref{eq:regret-oracle-indicators}. When $r^*(x)=1$, set $f_1^*(x,y)=1$ and $f_a^*(x,y)=0$ for $a>1$, representing an empty region. In either case,
\[
  \sum_a\mathbb{E}[f_a^*(X,Y(a))\mid X=x]=r^*(x).
\]
For $r^*(x)<1$, this identity follows from Proposition~\ref{prop:general-regret}, since $z^*(x)$ attains the maximum in \eqref{eq:general-regret-tail}; for $r^*(x)=1$, it holds by construction. Taking expectations and defining $b_a=\mathbb{E}[f_a^*(X,Y(a))]$ gives
\begin{equation}
  S=\sum_{a=1}^K b_a=\mathbb{E}[r^*(X)]\le\alpha,
  \label{eq:regret-marginal-normalizers}
\end{equation}
where the inequality follows from the feasibility of $(a^*,\nu^*)$. The oracle e-functions and weights are
\begin{equation}
  e_a^*(x,y)=\frac{f_a^*(x,y)}{b_a},\qquad
  w_a^*=
  \begin{cases}
  b_a/S,&S>0,\\
  1/K,&S=0,
  \end{cases}
\end{equation}
with the conventions $0/0=0$ and $t/0=+\infty$ for $t>0$.

The corresponding prediction region solving the rRA-CPO problem is obtained directly from the optimal policy--certificate pair $(a^*,\nu^*)$. Given a context $x$, let $z^*(x)$ be a maximizer in \eqref{eq:general-regret-tail} for $a=a^*(x)$ and $\nu=\nu^*(x)$. When $r^*(x)<1$, define
\begin{equation}
  \begin{aligned}
  C^*(x)=\bigl\{\mathbf{y}:\ &c_{a^*(x)}(y(a^*(x)))\le z^*(x),\\
  &h_{a^*(x),a}(z^*(x),c_a(y(a)))\le\nu^*(x) \ \text{for every }a\ne a^*(x)\bigr\}.
  \end{aligned}
  \label{eq:regret-optimal-rectangle}
\end{equation}
When $r^*(x)=1$, set $C^*(x)=\varnothing$. By Proposition~\ref{prop:general-regret}, the worst-case conditional noncoverage probability of $C^*(x)$ is $\rho_{a^*(x),x}(\nu^*(x))$. Applying the same argument as in \eqref{eq:conditional-risk-identity} to the miscoverage event $\{\mathbf Y\notin C^*(X)\}$ gives
\begin{equation}
  \sup_{Q\in\mathcal{P}_{\mathrm{obs}}}Q\{\mathbf{Y}\notin C^*(X)\}=\mathbb{E}\!\left[\rho_{a^*(X),X}(\nu^*(X))\right]\le \mathbb{E}[t^*(X)]\le\alpha.
\end{equation}
Moreover, every $\mathbf{y}\in C^*(x)$ satisfies
\begin{equation}
  \ell(a^*(x),\mathbf{y})\le\nu^*(x),
\end{equation}
and hence $B_{C^*}(x)\le\nu^*(x)$. Thus, $C^*$ is feasible for the rRA-CPO problem and has an objective value no larger than that of the optimal rRA-DPO solution. Because the two problems have the same optimal value by Theorem~\ref{thm:equivalence_CPO}, $C^*$ is optimal for rRA-CPO.

For actions with zero marginal failure contribution $b_a=0$, set $e_a^*(x,y)=+\infty$ when $f_a^*(x,y)>0$ and zero otherwise. If $S>0$, assign these actions weight $w_a^*=0$. If $S=0$, all contributions $b_a$ are zero, and we instead set $w_a^*=1/K$ for every action.

For $S>0$, each e-function with $b_a>0$ has expectation one, while the remaining e-functions have expectation zero; for $S=0$, all have expectation zero. In both cases the weights sum to one, so these valid e-functions can be combined using the extended weighted arithmetic merger
\begin{equation}
  G_{\mathbf{w}^*}^{\mathrm{ext}}(\mathbf{e}^*(x,\mathbf{y})) =\begin{cases} +\infty,&f_a^*(x,y(a))>0\text{ for some }a\text{ with }b_a=0,\\
  \sum_a w_a^*e_a^*(x,y(a)),&\text{otherwise}.
  \end{cases}
  \label{eq:regret-oracle-emerged}
\end{equation}

When $S>0$, the finite branch equals $\sum_a f_a^*(x,y(a))/S$. Because the indicators take values in $\{0,1\}$ and $S\le\alpha$, the merger is below $1/\alpha$ exactly when all indicators vanish. When $S=0$, the merger is zero when all indicators vanish and infinite otherwise. This proves \eqref{eq:regret-oracle-merged} in both cases.

For $r^*(x)<1$, the merged region coincides with the rectangle \eqref{eq:regret-optimal-rectangle}; when $r^*(x)=1$, both regions are empty. Hence it has the robust coverage and optimal decision objective established above. These marginal e-functions and weights therefore attain the rRA-eMO optimum.

Finally, let $(a_{\mathrm{e}}^*,\nu_{\mathrm{e}}^*)$ be the policy and certificate induced by $C^{\mathrm{e},*}$ through \eqref{eq:regionaction}--\eqref{eq:regiondecision}. Whenever $\mathbf{y}\in C^{\mathrm{e},*}(x)$, the oracle action $a^*(x)$ has loss at most $\nu^*(x)$. Since the induced policy minimizes the worst-case loss over this set, its certificate satisfies $\nu_{\mathrm{e}}^*(x)\le\nu^*(x)$. Consequently, $V_D(\alpha) \le \mathbb{E}[\nu_{\mathrm{e}}^*(X)] \le \mathbb{E}[\nu^*(X)] =V_D(\alpha)$, and the merged construction yields an optimal policy--certificate pair.

\section{Multi-marginal duality and the evidence-merging equivalence}
\label{app:evidence-duality}

In this section, we establish the key result underlying the evidence-merging equivalence in Theorem~\ref{thm:core-evidence}. Specifically, we show that the worst-case probability of any measurable event involving the potential outcomes can be expressed as a sum of marginal expectations. To this end, we specialize the multi-marginal duality and dual attainment results of \citet[Corollary~2.16 and Theorem~2.21]{kellerer1984} to our setting.

\begin{proposition}[Exact marginal representation]
\label{prop:core-conditional-certificate}
For every Borel set $D\subseteq\mathcal X\times\mathcal Y^K$, there exist Borel functions $f_a:\mathcal X\times\mathcal Y\to[0,1]$ satisfying
\begin{align}
  \sum_{a=1}^K f_a(x,y(a))&\ge\mathbf 1\{(x,\mathbf y)\in D\}
  \qquad\text{for all }(x,\mathbf y)\in\mathcal X\times\mathcal Y^K,
  \label{eq:core-evidence-pointwise}\\
  \sum_{a=1}^K\mathbb E[f_a(X,Y(a))]&=\sup_{Q\in\mathcal P_{\mathrm{obs}}}Q(D).
  \label{eq:core-evidence-bridge}
\end{align}
\end{proposition}
\begin{proof}
Write $\mu_a=P_{X,Y(a)}$ and let $\Gamma$ denote the set of all couplings of $\mu_1,\ldots,\mu_K$ on $(\mathcal X\times\mathcal Y)^K$. Therefore the set $\mathcal{P}_{\rm obs}$ in \eqref{eq:identifiedset} is precisely the set of laws of $(X,\mathbf Y)$ with these pair marginals. A coupling $\gamma\in\Gamma$ specifies a joint distribution of $(X_1,Y(1)),\ldots,(X_K,Y(K))$ such that $(X_a,Y(a))\sim\mu_a$ for every $a$. Although the variables $X_1,\ldots,X_K$ are identically distributed, they need not coincide almost surely, as required by our counterfactual formulation. To enforce a common context $X$, for any measurable event $D\subseteq\mathcal X\times\mathcal Y^K$, we define its indicator restricted to the event $\Delta=\{x_1=\cdots=x_K\}$ as
\[
 h_D\bigl((x_a,y(a))_{a=1}^K\bigr)
 =\mathbf 1\{(x_1,\ldots,x_K)\in\Delta\}\mathbf 1\{(x_1,\mathbf y)\in D\}.
\]
To apply Kellerer's duality theorem, we first show that restricting the indicator of $D$ to the diagonal allows us to optimize over all couplings in $\Gamma$ without changing the worst-case probability of $D$, i.e.,
\begin{equation}
 \sup_{\gamma\in\Gamma}\int h_D\,d\gamma
 =\sup_{Q\in\mathcal P_{\mathrm{obs}}}Q(D).
 \label{eq:diagonal-coupling}
\end{equation}
For any $Q\in\mathcal P_{\mathrm{obs}}$, let $(X,\mathbf Y)\sim Q$. Setting $X_a=X$ for every $a\in\mathcal A$ induces a coupling $\gamma\in\Gamma$ satisfying $\int h_D\,d\gamma=Q(D)$, which establishes the inequality $\geq$ in \eqref{eq:diagonal-coupling}.

Conversely, fix any coupling $\gamma\in\Gamma$. To establish the reverse inequality, we construct a distribution $Q\in\mathcal P_{\mathrm{obs}}$ satisfying $Q(D)\ge\int h_D\,d\gamma$. Since $h_D$ is nonnegative and vanishes on $\Delta^c$, it suffices to redistribute the probability mass on $\Delta^c$ onto $\Delta$ while preserving the pair marginals $\mu_a$.

To this end, observe that for any measurable $B\subseteq\mathcal X$ and $a\in\mathcal A$,
\[
 \gamma(X_a\in B,\Delta^c)=P_X(B)-\gamma(X_1\in B,\Delta),
\]
since $X_a\sim P_X$ and $X_a=X_1$ on $\Delta$. The right-hand side is independent of $a$. Hence, whenever $\gamma(\Delta^c)>0$, all contexts share the same conditional distribution given $\Delta^c$, which we denote by $\eta$. Accordingly, each conditional pair marginal admits the factorization
\[
 \gamma(X_a\in dx,Y(a)\in dy\mid\Delta^c)
 =\eta(dx)K_a(dy\mid x),
\]
where $K_a(dy\mid x)=\gamma(Y(a)\in dy\mid X_a=x,\Delta^c)$. We can therefore redistribute the mass on $\Delta^c$ by drawing a common context $X\sim\eta$ and sampling the potential outcomes independently according to $K_a(\cdot\mid X)$. This preserves each conditional pair marginal by construction. Leaving the original mass on $\Delta$ unchanged, we obtain the desired distribution $Q$, establishing \eqref{eq:diagonal-coupling}.

Since the underlying spaces are standard Borel and $h_D$ is bounded and Borel measurable, multi-marginal duality and dual attainment \citep[Corollary~2.16 and Theorem~2.21]{kellerer1984} yield nonnegative measurable functions $f_a$ satisfying
\begin{align*}
 \sum_{a=1}^K f_a(x_a,y(a))&\ge h_D\bigl((x_a,y(a))_{a=1}^K\bigr),\\
 \sum_{a=1}^K\int f_a\,d\mu_a&=\sup_{\gamma\in\Gamma}\int h_D\,d\gamma,
\end{align*}
where the first inequality holds pointwise. Since $h_D\le 1$, truncating each $f_a$ at one preserves feasibility and, by weak duality, optimality.  Restricting the first inequality to $\Delta$ and invoking \eqref{eq:diagonal-coupling} completes the proof.
\end{proof}

\section{Merging marginal p-values is a lossless representation}
\label{sec:pvalues}
In this section, we show that the lossless representation based on merging marginal e-values developed in Section~\ref{sec:evidence} admits an equivalent formulation in terms of marginal p-values and p-merging functions. We first review marginal p-functions and p-merging functions, then formulate the robust risk-averse p-merging optimization problem, and finally show how the weighted-arithmetic e-value construction can be mapped into an equivalent p-value construction without increasing the objective.

\subsection{p-values and p-merging functions}
\begin{definition}[P-function]
Let $P$ be a probability measure on a measurable space $\mathcal{Z}$. A p-function with respect to $P$ is a measurable map $p:\mathcal{Z}\to[0,1]$ satisfying
\[
  \mathbb{P}_{Z\sim P}\{p(Z)\le u\}\le u,\qquad u\in[0,1].
\]
Equivalently, $p(Z)$ is a p-variable under $P$.
\end{definition}

For each action $a$, we apply this definition to $P_{X,Y(a)}$ and call the resulting map $p_a:\mathcal{X}\times\mathcal{Y}\to[0,1]$ a marginal p-function,
\begin{equation}
  P_{X,Y(a)}\{p_a(X,Y(a))\le u\}\le u,\qquad u\in[0,1].
  \label{eq:marginal-p-function}
\end{equation}
Small values of $p_a(x,y)$ represent evidence against the candidate outcome $y$. Accordingly, the marginal p-function defines the prediction set
\begin{equation}
  C_{p_a,\alpha}(x)=\{y\in\mathcal{Y}:p_a(x,y)>\alpha\},
  \label{eq:marginal-p-region}
\end{equation}
which, by \eqref{eq:marginal-p-function}, satisfies
\begin{equation}
  P_{X,Y(a)}\{Y(a)\in C_{p_a,\alpha}(X)\}\ge1-\alpha.
\end{equation}

Multiple p-values can be combined into a valid p-value through a p-merging function.

\begin{definition}[P-merging function]
A p-merging function is a measurable, coordinatewise nondecreasing map $F:[0,1]^K\to[0,1]$ such that, for every collection of arbitrarily dependent p-variables $(P_1,\ldots,P_K)$,
\begin{equation}
  \mathbb{P}\{F(P_1,\ldots,P_K)\le u\}\le u,\qquad u\in[0,1].
  \label{eq:marginal-p-merger}
\end{equation}
\end{definition}
Given marginal p-functions and a p-merging function, define the corresponding prediction set
\begin{equation}
  C_{p,F}(x)=\{\mathbf{y}\in\mathcal{Y}^K: F(p_1(x,y(1)),\ldots,p_K(x,y(K)))>\alpha\},
  \label{eq:p-merged-region}
\end{equation}
and note that, for every $Q\in\mathcal{P}_{\mathrm{obs}}$, the merged p-value satisfies \eqref{eq:marginal-p-merger} and therefore
\begin{equation}
  \sup_{Q\in\mathcal{P}_{\mathrm{obs}}} Q\{\mathbf{Y}\notin C_{p,F}(X)\}\le\alpha.
  \label{eq:p-merged-validity}
\end{equation}

\subsection{Robust risk-averse p-merging optimization}
We define robust risk-averse p-merging optimization (rRA-pMO) by jointly optimizing the marginal p-functions and their merger to minimize the expected set-induced certificate
\begin{equation}
  \begin{aligned}
  V_P(\alpha)=\inf_{p_1,\ldots,p_K,F}\quad &\mathbb{E}_{P_X}[B_{C_{p,F}}(X)]\\
  \text{subject to}\quad &P_{X,Y(a)}\{p_a(X,Y(a))\le u\}\le u,\quad u\in[0,1],\ a\in[K].
  \end{aligned}
  \label{eq:core-pvalue-value}
\end{equation}
The infimum is over measurable functions $p_a:\mathcal{X}\times\mathcal{Y}\to[0,1]$ and p-merging functions $F$.

By \eqref{eq:p-merged-validity}, every admissible choice in rRA-pMO induces a feasible region for rRA-CPO, so $V_C(\alpha)\le V_P(\alpha)$. The following theorem establishes equality. Its proof shows that a calibrated additive p-merger, with a modification on zero inputs, suffices to attain the same optimal value.

\begin{theorem}[Oracle p-value-merging equivalence]
\label{thm:core-pvalues}
For $0<\alpha<1$, it holds
\begin{equation}
  V_D(\alpha)=V_C(\alpha)=V_E(\alpha)=V_P(\alpha).
\end{equation}
\end{theorem}
The proof of Theorem \ref{thm:core-pvalues} provides an explicit construction showing that any solution of rRA-eMO in the form of e-function and extended arithmetic e-merger can be converted into a set of p-functions and p-merger that yields a set with a loss that is no larger than that of rRA-eMO.

\begin{proof}[Proof of Theorem \ref{thm:core-pvalues}]

We first prove $V_C(\alpha)\le V_P(\alpha)$. If $p_1,\ldots,p_K$ are marginal p-functions and $F$ is a p-merging function, then for every $Q\in\mathcal{P}_{\mathrm{obs}}$ the random variables $p_a(X,Y(a))$ are p-values, regardless of their dependence under $Q$. The defining property of $F$ therefore gives \eqref{eq:p-merged-validity}. Hence every admissible p-merged region is feasible for \eqref{eq:cpo}, and
\[
  V_C(\alpha)\le V_P(\alpha).
\]

For the reverse inequality, fix any admissible $(\mathbf e,\mathbf w)$ for rRA-eMO and set $J=\{a:w_a>0\}$. To preserve inclusion of prediction sets, we construct p-values whose calibrated e-values dominate the original ones pointwise.

Let $E$ be any e-variable, with weak survival function $H(t)=\mathbb P\{E\ge t\}$ for $t\in[0,\infty]$. Since $\mathbb E[E]\le1$, $H(\infty)=0$. Then $H(E)$ is a p-variable. Indeed, for $u\in[0,1]$, the set $\{t:H(t)\le u\}$ is an upper interval. If it contains its left endpoint $t_0$, the probability that $E$ lies in it equals $H(t_0)\le u$. Otherwise, choose $t_n$ in the interval decreasing to $t_0$. The events $\{E\ge t_n\}$ increase to $\{E>t_0\}$, so their limiting probability is at most $u$.

Define the nonincreasing function
\[
  g(u)=\sup\{t\ge0:H(t)\ge u\},\quad 0<u\le1,\qquad g(0)=+\infty.
\]
Integrating the indicator of $\{(t,u):0<u\le H(t)\}$ in either order gives
\[
  \int_0^1g(u)\,du=\int_0^\infty H(t)\,dt=\mathbb E[E]\le1.
\]
Thus $g$ is a p-to-e calibrator, since any p-variable stochastically dominates a uniform random variable. Moreover, $g(H(t))\ge t$ for every $t\in[0,\infty]$ by the definition of the supremum.

For each action, apply this construction to $E_a=e_a(X,Y(a))$, obtaining $H_a$ and $g_a$. Set $p_a(x,y)=H_a(e_a(x,y))$ for all actions, including those with zero weight. Then $p_a$ is a marginal p-function and $g_a(p_a(x,y))\ge e_a(x,y)$ for every $(x,y)$. Define

\begin{equation}
  F_{\mathbf{w},\mathbf{g}}(\mathbf{p})=\min\left\{1,\frac{1}{\sum_{a\in J}w_ag_a(p_a)}\right\}, \qquad 1/0=+\infty,\quad 1/(+\infty)=0.
  \label{eq:calibrated-additive-p-merger}
\end{equation}
This is a p-merging function under arbitrary dependence: each $g_a(P_a)$ is an e-variable, their weighted sum has expectation at most one, and Markov's inequality gives the required p-value validity.

The extended arithmetic merger is infinite whenever any input is infinite, even at a coordinate with zero weight. To preserve this exclusion, use the following modification.

\begin{equation}
  F^{\mathrm{null}}_{\mathbf{w},\mathbf{g}}(\mathbf{p})=
  \begin{cases}
  0,&p_a=0\text{ for some }a,\\
  F_{\mathbf{w},\mathbf{g}}(\mathbf{p}),&p_a>0\text{ for every }a.
  \end{cases}
  \label{eq:null-augmented-p-merger}
\end{equation}
This merger is coordinatewise nondecreasing and remains valid because a p-variable equals zero only on a null event. If $F^{\mathrm{null}}_{\mathbf w,\mathbf g}(\mathbf p(x,\mathbf y))>\alpha$, all marginal p-values are positive, so all marginal e-values are finite. Consequently,
\[
 G_{\mathbf w}^{\mathrm{ext}}\bigl((e_a(x,y(a)))_{a=1}^K\bigr)
 \le \sum_{a\in J}w_a g_a(p_a(x,y(a)))<1/\alpha.
\]
The p-merged region is therefore contained in $C_{\mathbf e,\mathbf w}(x)$ for every $x$ and has no larger objective. Taking infima yields $V_P(\alpha)\le V_E(\alpha)$. Combining this with $V_C(\alpha)\le V_P(\alpha)$ and Theorem~\ref{thm:core-evidence} proves the assertion.
\end{proof}

\section{rRA-pMO solution for pairwise counterfactual losses}
\label{app:rRA-pMO_regret}

For the pairwise loss in \eqref{eq:pairwise-loss}, the indicator structure of the marginal evidence allows the optimal region to be represented using the simpler extended weighted Bonferroni merger. We construct the same region $C^{\mathrm{e},*}(x)$ as in \eqref{eq:regret-oracle-merged}: it coincides with the rectangle \eqref{eq:regret-optimal-rectangle} when $r^*(x)<1$ and is empty when $r^*(x)=1$. Using the same definition of $f_a^*(x,y)$ and $b_a$ defined in \eqref{eq:regret-oracle-indicators} and \eqref{eq:regret-marginal-normalizers}, for every coordinate with $b_a>0$, set
\begin{equation}
  p_a^*(x,y)=
  \begin{cases}
  b_a,&f_a^*(x,y)=1,\\
  1,&f_a^*(x,y)=0.
  \end{cases}
  \label{eq:regret-oracle-pfunctions}
\end{equation}
For $b_a=0$, set $p_a^*(x,y)=0$ when $f_a^*(x,y)>0$ and one otherwise.

Every $p_a^*$ is marginally super-uniform, in fact for $b_a>0$ and $u\in[0,1)$,
\[
  \mathbb{P}\{p_a^*(X,Y(a))\le u\} =b_a\mathbf{1}\{b_a\le u\}\le u,
\]
while for $b_a=0$, the p-function equals one almost surely.

Using $w_a^*=b_a/S$ when $S>0$ and $w_a^*=1/K$ when $S=0$, as above, define the extended weighted Bonferroni merger as
\begin{equation}
  F_{\mathrm{Bonf},\mathbf{w}^*}^{\mathrm{ext}}(\mathbf{p}^*(x,\mathbf{y})) =
  \begin{cases}
  0,&p^*_a(x,y(a))=0\text{ for some }a,\\
  \displaystyle\min\left\{1, \min_{a:w_a^*>0}\frac{p^*_a(x,y(a))}{w_a^*}\right\},&\text{otherwise}.
  \end{cases}
  \label{eq:weighted-bonferroni-merger}
\end{equation}

The resulting region satisfies
\begin{equation}
  C^{\mathrm{p},*}(x)=\left\{\mathbf{y}\in\mathcal{Y}^K:F_{\mathrm{Bonf},\mathbf{w}^*}^{\mathrm{ext}}(\mathbf{p}^*(x,\mathbf{y}))>\alpha\right\} =\prod_{a=1}^K\left\{y\in\mathcal{Y}:p_a^*(x,y)>\alpha w_a^*\right\}.
  \label{eq:regret-oracle-bonferroni-region}
\end{equation}
Indeed, when $S>0$, a failed active coordinate has $p_a^*/w_a^*=b_a/(b_a/S)=S\le\alpha$, a failed inactive coordinate activates the zero branch, and all nonfailed coordinates have p-value one. When $S=0$, all p-functions take value zero on marginal-null violations and one otherwise; with the uniform weights chosen above, the merged p-value is zero if any indicator is positive and one otherwise. Hence \eqref{eq:regret-oracle-bonferroni-region} holds in both cases, and
\[
  C^{\mathrm{p},*}(x)=\prod_{a=1}^K\{y\in\mathcal{Y}:f_a^*(x,y)=0\}=C^{\mathrm{e},*}(x).
\]
Thus optimized weighted Bonferroni is oracle-optimal for the pairwise loss, with the same empty-region convention when $r^*(x)=1$.

\section{Finite-sample marginal conformal calibration via p-values}
\label{app:regret-calibration_p_values}

This appendix gives the p-value representation of the e-value procedure in Section~\ref{sec:regret-e-calibration}. We use the same fitted design, signed scores and violation indicators \eqref{eq:regret-e-signed-scores}, and fitted contributions and allocation weights \eqref{eq:regret-e-fitted-contributions}. The calibrated regions, policies, and certificates agree pointwise under the same tie-breaking conventions.

\paragraph{Fitting phase} Mirroring the oracle p-value construction, define the fitted p-functions by
\begin{equation}
  \widehat p_a^{\mathrm{fit}}(x,y)=
  \begin{cases}
  \widehat b_a,&\widehat f_a(x,y)=1,\\
  1,&\widehat f_a(x,y)=0.
  \end{cases}
  \label{eq:regret-fitted-pfunctions}
\end{equation}
This definition also covers $\widehat b_a=0$, assigning zero to fitted violations. If $\widehat S\le\alpha$, the fitted rectangle \eqref{eq:regret-fitted-arithmetic-region} has the equivalent extended weighted-Bonferroni representation
\begin{equation}
  \widehat C(x) =\left\{\mathbf{y}:F_{\mathrm{Bonf},\widehat{\mathbf{w}}}^{\mathrm{ext}}\!\left(\widehat{\mathbf{p}}^{\mathrm{fit}}(x,\mathbf{y})\right)>\alpha\right\} =\prod_{a=1}^K\{y\in\mathcal{Y}:\widehat p_a^{\mathrm{fit}}(x,y)>\alpha\widehat w_a\}.
  \label{eq:regret-fitted-bonferroni-region}
\end{equation}
Indeed, when $\widehat S>0$, each positive-weight violation gives $\widehat p_a^{\mathrm{fit}}/\widehat w_a=\widehat S\le\alpha$, while a violation with $\widehat b_a=0$ activates the merger's zero branch. When $\widehat S=0$, every violation activates that branch. The fitted p-functions need not be valid under the true marginals; the following calibration uses their underlying scores rather than their two-level values.

\paragraph{Calibration phase} Use the independent calibration sample and logging assumptions from Section~\ref{sec:regret-e-calibration}, with action-specific index sets $I_a$ and importance weights $q_a$ defined in \eqref{eq:regret-e-calibration-weights}. Define the weighted conformal p-functions
\begin{equation}
  p_a^{\mathrm{cal}}(x,y)= \frac{q_a(x)+\sum_{i\in I_a}q_a(X_i) \mathbf{1}\{\widehat s_a(X_i,Y_i)\ge\widehat s_a(x,y)\}} {q_a(x)+\sum_{i\in I_a}q_a(X_i)}.
  \label{eq:regret-conformal-pvalue}
\end{equation}
The common factor $\mathbb{P}(A=a)$ in \eqref{eq:regret-e-calibration-weights} cancels, so $q_a\propto1/\pi_a$ may be used. If $I_a$ is empty, the p-function equals one. Weighted conformal validity under covariate shift \citep{tibshirani,leicandes}, conditional on the fitted design, gives
\begin{equation}
  \mathbb{P}_{\mathcal{D}_{\mathrm{cal}},(X,Y(a))} \{p_a^{\mathrm{cal}}(X,Y(a))\le u\}\le u, \qquad u\in[0,1].
  \label{eq:regret-conformal-superuniform}
\end{equation}
Unlike the fitted p-functions, these rank the full signed scores against independent calibration scores. Their validity averages over the calibration sample and an independent target observation.

The resulting weighted-Bonferroni region is
\begin{equation}
  C_\alpha^{\mathrm{cal}}(x) =\bigcap_{a:\widehat w_a>0} \{\mathbf{y}:p_a^{\mathrm{cal}}(x,y(a))>\alpha\widehat w_a\}.
  \label{eq:regret-calibrated-p-region}
\end{equation}
To connect this region to the main-text construction, let $\widehat H_{a,x}$ be the weighted score distribution in \eqref{eq:weighted_score_distribution} and let $\tau_a(x)=\mathcal{Q}_{1-\alpha\widehat w_a}(\widehat H_{a,x})$ be the quantile in \eqref{eq:regret-calibrated-efunctions}. For each positive-weight coordinate and finite candidate score,
\[
  p_a^{\mathrm{cal}}(x,y)=1-\widehat H_{a,x}(( -\infty,\widehat s_a(x,y))),
\]
so the quantile convention gives
\begin{equation}
  p_a^{\mathrm{cal}}(x,y)>\alpha\widehat w_a \quad\Longleftrightarrow\quad \widehat s_a(x,y)\le\tau_a(x).
  \label{eq:regret-calibration-p-e-identity}
\end{equation}
The weak upper-tail comparison in \eqref{eq:regret-conformal-pvalue} retains scores equal to the quantile, handling ties consistently. Thus
\[
  C_\alpha^{\mathrm{cal}}(x)=C_\alpha^{\mathrm{e},cal}(x),
\]
and the main-text e-functions \eqref{eq:regret-calibrated-efunctions} can equivalently be written as
\[
  e_a^{\mathrm{cal}}(x,y) =\frac{\mathbf{1}\{p_a^{\mathrm{cal}}(x,y)\le\alpha\widehat w_a\}}{\alpha\widehat w_a} \quad\text{when }\widehat w_a>0,
\]
with $e_a^{\mathrm{cal}}=0$ otherwise. Both calibrated constructions leave zero-weight coordinates unrestricted. Unlike the oracle construction, they do not retain exclusions on marginal-null outcomes for these coordinates; this does not affect the finite-sample guarantee.

Applying the same region-to-decision rule \eqref{eq:regret-calibrated-e-decision} therefore gives identical policies and certificates:
\begin{equation}
  a_{\mathrm{cal}}(x)=a_{\mathrm{e},cal}(x),\qquad \nu_{\mathrm{cal}}(x)=\nu_{\mathrm{e},cal}(x).
  \label{eq:regret-calibrated-decision}
\end{equation}
The finite-sample guarantee consequently follows from Proposition~\ref{prop:regret-calibrated-e-validity}. It can also be verified directly from the p-value representation:
\begin{proposition}[Finite-sample validity of p-value boundary calibration]
\label{prop:regret-calibrated-validity}

For any bounded measurable loss $\ell$, under the assumptions of Proposition~\ref{prop:regret-calibrated-e-validity}, conditional on the fitted design,
\begin{equation}
  \sup_{Q\in\mathcal{P}_{\mathrm{obs}}} \mathbb{P}_{\mathcal{D}_{\mathrm{cal}},(X,\mathbf{Y})\sim Q} \{ \ell(a_{\mathrm{cal}}(X),\mathbf{Y})>\nu_{\mathrm{cal}}(X)\} \le\alpha.
  \label{eq:regret-calibrated-guarantee}
\end{equation}
The probability averages over calibration data and an independent target vector.
\end{proposition}
\begin{proof}
For every compatible $Q$, the target coordinate $(X,Y(a))$ has its identified marginal law. Applying \eqref{eq:regret-conformal-superuniform} at $u=\alpha\widehat w_a$ and taking a union bound gives
\[
  \mathbb{P}\{\mathbf{Y}\notin C_\alpha^{\mathrm{cal}}(X)\} \le\sum_{a:\widehat w_a>0}\alpha\widehat w_a=\alpha.
\]

The induced policy's loss can exceed its certificate only when the target vector lies outside the calibrated region. Taking the supremum over compatible $Q$ proves the claim.
\end{proof}

\end{document}